\documentclass[letterpaper]{article}
\usepackage[preprint]{aaai2027-arxiv}
\usepackage[hyphens]{url}
\usepackage{graphicx}
\usepackage{natbib}
\usepackage{caption}
\usepackage{booktabs}
\usepackage{amsmath}
\usepackage{amssymb}
\usepackage{algorithm}
\usepackage{algorithmic}
\usepackage{multirow}
\usepackage[hidelinks]{hyperref}

\copyrighttext{Accepted to the 41st AAAI Conference on Artificial Intelligence (AAAI-27).}

\title{DiffuSchEd: Encoder-only Diffusion for Job Shop Scheduling \\ in Latent Solution Space}

\author{
    Xiangjie Xiao\textsuperscript{\rm 1},
    Ziwei Huang\textsuperscript{\rm 1},
    Ni Zhang\textsuperscript{\rm 1},
    Cong Zhang\textsuperscript{\rm 2}\thanks{Cong Zhang used to be affiliated with Nanyang Technological University,
    Huawei Noah’s Ark Lab, and TikTok Singapore. Now he is an independent researcher.},
    Zhiguang Cao\textsuperscript{\rm 1}\corresponding
}
\affiliations{
    \textsuperscript{\rm 1}School of Computing and Information Systems, Singapore Management University\\
    \textsuperscript{\rm 2}Independent Researcher\\
    xj.xiao.2024@phdcs.smu.edu.sg, ziweihuang@smu.edu.sg, ni.zhang.2025@phdcs.smu.edu.sg,\\
    cong.zhang92@gmail.com, zgcao@smu.edu.sg
}

\begin{document}
\pdfsuppressptexinfo=8

\maketitle

\begin{abstract}
The Job Shop Scheduling Problem (JSSP) is a classical combinatorial optimization task characterized by heavily coupled precedence and machine capacity constraints. 
While recent learning-based methods in scheduling follow either sequential construction or iterative improvement paradigms, they are typically implemented with decoder-only or encoder-decoder frameworks that interleave step-wise neural decisions with scheduling environment interactions, limiting efficient refinement of complete solutions.
In this paper, we address this limitation by proposing DiffuSchEd for JSSP.
We formalize its underlying encoder-only learning pipeline, which predicts complete solution representations in a latent solution space and maps them to feasible solution space through decoding.
We instantiate this framework using the operation relations of a disjunctive graph and jointly design three interdependent components around this representation (solution encoding, decoding strategy, and training objective).
For this instantiation, we adopt discrete diffusion with a denoiser parameterized by an edge-aware Transformer to progressively refine these representations over multiple inference steps.
Across open benchmarks, DiffuSchEd consistently outperforms strong learning-based baselines and achieves state-of-the-art performance.
Code is available at \url{https://github.com/XiangjieXiao/DiffuSchEd}.
\end{abstract}

\section{Introduction}
Job Shop Scheduling Problem (JSSP) is an NP-hard combinatorial optimization problem (COP) with broad applications in manufacturing~\citep{homayouni2021production,xiong2022survey}, logistics~\citep{cai2023real}, and computing systems~\citep{qiang2026dash,xiao2025neural}.
Each job comprises operations on specified machines, and the objective is to minimize the \textit{makespan} subject to job precedence and machine capacity constraints.
Its practical relevance and computational difficulty have made JSSP a widely used benchmark problem in COPs~\citep{drakulic2024goal}.

Recent neural combinatorial optimization methods for JSSP mainly follow either the construction or improvement paradigm. Construction methods sequentially dispatch operations according to neural scores until a complete schedule is obtained, while maintaining feasibility throughout the construction process~\citep{L2D,ijcai2023p594,SLIM,lee2024graph}. Improvement methods instead start from an existing feasible schedule and iteratively modify it through learned selections of local moves, allowing previous decisions to be revised and additional computation to be introduced through more improvement steps~\citep{L2S,TBGAT}.

\begin{figure}[t]
\centering
\includegraphics[width=0.99\columnwidth]{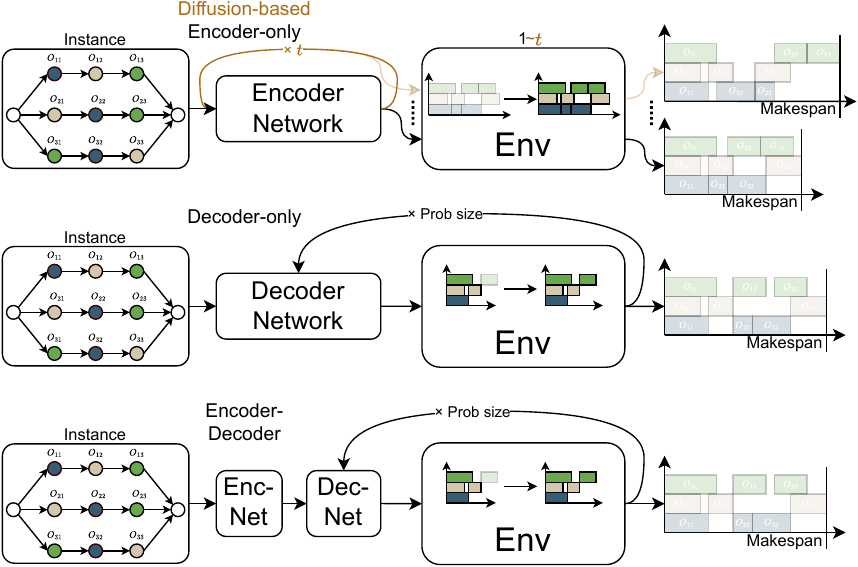}
\caption{Learning-based scheduling frameworks.}
\label{fig:framework_comparison}
\end{figure}

Despite their different solution procedures, existing learning-based JSSP methods are typically implemented with decoder-only or encoder-decoder frameworks. Although an encoder-decoder framework can reuse an encoded instance representation, both frameworks rely on a neural decoder to make step-wise decisions and therefore repeatedly interleave neural inference with procedures involving the scheduling environment, such as state updates and constraint handling. This coupling is particularly costly for JSSP because the environment must maintain precedence, machine capacity, and operation timing constraints. As shown in Table~\ref{tab:runtime_breakdown}, these procedures consume approximately $50\%$ of inference time and can rise to around $80\%$ on larger instances. Consequently, increasing neural computation for deeper solution refinement also introduces repeated environment interactions, limiting the efficiency and flexibility of step-wise frameworks, as illustrated in Fig.~\ref{fig:framework_comparison}.

Motivated by this shared limitation, 
we propose \emph{DiffuSchEd} and formalize its underlying \emph{encoder-only} framework for JSSP.
Rather than predicting one scheduling action at a time, the neural component operates on a complete latent solution representation, which is mapped to a feasible schedule through a decoding strategy. This formulation decouples neural refinement from step-wise environment interactions because feasibility is enforced only during decoding.

Related solution-level prediction approaches, particularly heatmap-based methods, have demonstrated strong performance in neural routing solvers. Such predictions can be mapped to feasible solutions by lightweight heuristic rules or used as guidance for stronger search and meta-heuristic procedures that generate multiple candidate solutions~\citep{joshi2019efficient,ye2023deepaco}. 
In our graph-based instantiation, we represent solutions using the operation relations of a disjunctive graph and predict a heatmap over these relations.
However, extending this heatmap-based approach from routing to scheduling is challenging because JSSP has more complex feasibility constraints and stronger global dependencies among scheduling decisions\footnote{For example, a local schedule error may propagate through job precedence constraints and machine conflicts, delaying all subsequent operations on the affected jobs and machines, and eventually changing the final makespan.}. 
These dependencies make it difficult to predict an informative operation-relation heatmap in a single pass
\footnote{This limitation is also supported by our ablation study in Table~\ref{tab:ablation}, where removing diffusion refinement yields a large performance degradation, as does DiffuSchEd's first prediction in Fig.~\ref{fig:decoder_comparison}}.

Inspired by the success of diffusion models in routing and broader COPs~\citep{sun2023difusco,li2023t2t,li2024fast,wang2025efficient},
we adopt discrete diffusion to overcome the limitations of one-shot heatmap prediction by iteratively refining representations of complete JSSP solutions in a latent solution space. 
DiffuSchEd can be viewed as an improvement method in a broad sense, but performs improvement in the latent space. Each denoising step refines a complete operation representation that is not required to correspond to a feasible schedule, while feasibility is enforced only when selected representations are decoded.
In this paper, our main contributions are summarized as follows:

\begin{itemize}
    \item We formalize an encoder-only framework, providing a systematic formulation for adapting it to JSSP.
    The framework requires the joint design of solution encoding, decoding strategy, and the training objective.

    \item We instantiate this framework using the operation relations of a disjunctive graph and adopt discrete diffusion with a denoiser parameterized by an edge-aware Transformer to iteratively refine operation-relation heatmaps in the latent solution space.

    \item Experiments on various public benchmarks demonstrate that our method achieves state-of-the-art performance.
\end{itemize}

\section{Preliminary}
\subsection{Job Shop Scheduling Problem}
Let $\mathcal{O}$ denote the set of operations to be executed in a JSSP instance\footnote{
Operations are the basic execution units in JSSP.
For simplicity, in subsequent sections, unless otherwise specified, we use a single index to refer to an operation; e.g., $O_i$ and $O_j$ denote two distinct operations.
},
$\mathcal{J}=\{J_i\}_{i=1}^{n}$ the set of jobs, and
$\mathcal{M}=\{M_k\}_{k=1}^{m}$ the set of machines.
In the classical JSSP setting, each job contains exactly one operation on each machine. Thus, each job $J_i$ consists of a sequence of operations $\mathcal{O}_i=(O_{i1}, \ldots, O_{ij}, \ldots, O_{im})$ with predefined precedence relations.
Each operation $O_{ij}$ must be processed on a specified machine $M_{\mu_{ij}}\in\mathcal{M}$ for a duration $d_{ij}$, where $\mu_{ij}\in\{1,\ldots,m\}$ denotes the assigned machine index.
The start and completion time of operation $O_{ij}$ are denoted by $S_{ij}$ and $C_{ij}=S_{ij}+d_{ij}$, respectively.
A feasible solution must satisfy two types of constraints.
First, the job precedence constraints require that operations within the same job follow their precedence, i.e., operation $O_{ij}$ cannot start before $O_{i,j-1}$ is completed.
Second, the machine capacity constraints require that each machine processes at most one operation at a time.
The objective is to find a feasible solution satisfying all the above constraints while minimizing the \textit{makespan} $C_{\max}$, i.e., the maximum completion time over all operations: $C_{\max}=\max_{O_{ij}\in\mathcal{O}} C_{ij}$.

\section{Method}
\begin{figure*}[t]
    \centering
    \includegraphics[width=0.8\textwidth]{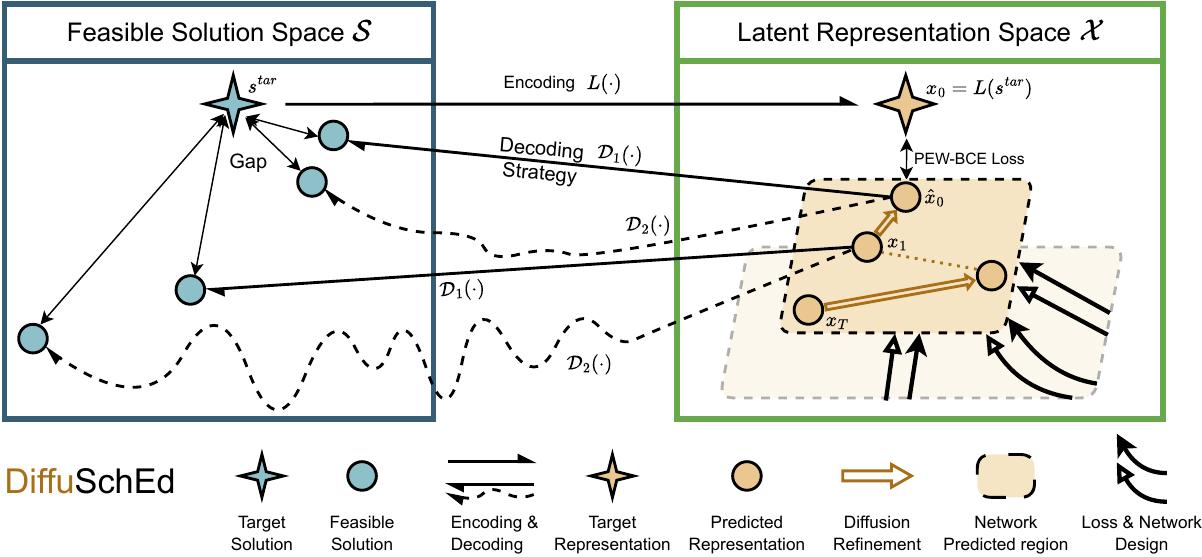}
    \caption{Overview of DiffuSchEd. The model learns and refines heatmaps in a latent space, while the decoding strategy maps the refined heatmap back to the feasible solution space. The same representation may yield different solutions under different decoding strategies, and the loss and network designs guide network predictions toward the target representation.}
    \label{fig:framework}
\end{figure*}

Figure~\ref{fig:framework} provides an overview of DiffuSchEd. 
In Sec.~\ref{sec:encoder_only_framework}, we first formulate encoder-only framework for JSSP and discuss the joint design of its three interdependent components: solution encoding, decoding strategy, and training objective.
We then introduce diffusion as an iterative refinement process over latent solution representations in Sec.~\ref{sec:diffusion_refinement}. Finally, Sec.~\ref{sec:net_arc} presents the edge-aware Transformer used to parameterize the denoising process.

\subsection{Encoder-only Framework for JSSP}
\label{sec:encoder_only_framework}

\paragraph{Framework definition.}
\label{sec:encoder_only_definition}
We define encoder-only learning as an architectural framework in which neural inference operates on complete solution representations rather than individual scheduling actions.\footnote{Here, \emph{framework} refers to the architectural organization of the neural model, whereas \emph{paradigm} refers to a high-level solution procedure such as construction or improvement.}
Appendix~\ref{app:ex_frameworks} explains the rationale for distinguishing encoder-only, encoder-decoder, and decoder-only frameworks and formalizes their differences.
In its basic form, the neural component predicts a complete latent representation from the instance, which is subsequently mapped to a feasible schedule through a decoding strategy:
\begin{equation}
    \xi=\mathcal{I}, \qquad
    \hat{x}=f_{\theta}(\xi), \qquad
    \hat{s}=\mathcal{D}(\mathcal{I},\hat{x}).
    \label{eq:encoder_only_framework}
\end{equation}
Here, $\mathcal{D}$ converts $\hat{x}\in\mathcal{X}(\mathcal{I})$ into a feasible schedule $\hat{s}\in\mathcal{S}(\mathcal{I})$.
This organization separates neural refinement from feasibility enforcement and avoids intermediate scheduling environment interactions.

\paragraph{Solution encoding.}
\label{sec:sol_enc}
We instantiate the latent representation using the operation relations of a disjunctive graph; Appendix~\ref{app:solution_representation} compares this choice with sequence-based representations.
For a feasible schedule $s\in\mathcal{S}(\mathcal{I})$, its clean binary representation is
\begin{equation}
    x_0=L(s)\in\{0,1\}^{N\times N},
    \label{eq:operation_relation_label}
\end{equation}
where $x_{0,ij}=1$ indicates that operation $O_j$ is the immediate successor of $O_i$ in their shared machine sequence.
Rather than directly predicting $x_0$, the neural component outputs its probabilistic relaxation:
\begin{equation}
    \mathcal{H}(\mathcal{I})=[0,1]^{N\times N},
    \qquad
    \hat{H}=H_{\theta}(\mathcal{I})\in\mathcal{H}(\mathcal{I}).
    \label{eq:heatmap_prediction}
\end{equation}
For each candidate relation between two distinct operations processed on the same machine, $\hat{H}_{ij}$ estimates the probability that $i\rightarrow j$ belongs to the target machine order.

\paragraph{Decoding strategy.}
\label{sec:decoding_strategy}
An arbitrary heatmap need not correspond to a feasible schedule.
Ideally, decoding selects the feasible solution whose binary relation label best matches the predicted heatmap:
\begin{equation}
    s^*(\mathcal{I},H)
    =
    \mathcal{D}(\mathcal{I},H)
    :=
    \arg\min_{s\in\mathcal{S}(\mathcal{I})}
    \ell\bigl(L(s),H\bigr),
    \label{eq:decoder_definition1}
\end{equation}
where $\ell$ measures the discrepancy between the relation label and heatmap.
This objective suggests two coupled principles: \textbf{P1 (decoding alignment):} favor high-probability relations during decoding; and \textbf{P2 (training alignment):} strengthen the sparse positive relations expected in the target schedule.
Guided by \textbf{P1}, our decoding strategy extracts machine queues from high-probability relations, repairs precedence conflicts, and applies an insertion-based schedule generation scheme~\citep{artigues2005schedule,giffler1960algorithms}.
Its detailed objective and algorithm are provided in Appendix~\ref{app:decoding_training_details}.

\paragraph{Training objective.}
\label{sec:training_objective}
Guided by \textbf{P2}, we train only on candidate directed relations between operations processed on the same machine.
Because only direct successor relations are positive, standard BCE can be dominated by negative edges.
For an $n\times m$ instance, their negative-to-positive ratio is $\rho(\mathcal{I})=n-1$.
We therefore weight positive relations by $\rho(\mathcal{I})$:
\begin{equation}
\label{eq:pew_bce_loss}
\begin{aligned}
\mathcal{L}_{\mathrm{PEW\text{-}BCE}}
=
-\sum_{(i,j)\in\mathcal{E}(\mathcal{I})}
\Bigl[
&\rho(\mathcal{I})x_{0,ij}\log \hat{H}_{ij} \\
&+
(1-x_{0,ij})\log(1-\hat{H}_{ij})
\Bigr].
\end{aligned}
\end{equation}
This weighting makes the predicted heatmap more informative for probability-aware decoding.
The standard BCE objective and imbalance derivation are detailed in Appendix~\ref{app:decoding_training_details}.

\subsection{Discrete Diffusion-based Latent Refinement} \label{sec:diffusion_refinement}

Without diffusion, the encoder-only framework predicts an operation relation heatmap $\hat{H}=f_\theta(\mathcal{I})$ in one shot and obtains $\hat{s}=\mathcal{D}(\mathcal{I},\hat{H})$.
DiffuSchEd instead regards the target relation label $x_0=L(s^{\mathrm{tar}})$ as a clean latent representation and iteratively refines its noisy counterpart $x_t$.
At diffusion step $t$, the model predicts
\begin{equation}
\hat{x}_0=f_\theta(x_t,t,\mathcal{I}),
\qquad
\hat{s}=\mathcal{D}(\mathcal{I},\hat{x}_0),
\label{eq:diffusion_prediction}
\end{equation}
where $\hat{x}_0\in\mathcal{H}(\mathcal{I})$ is a probabilistic prediction of the clean binary latent.
Diffusion therefore leaves the solution encoding and decoding strategy unchanged while replacing one-shot prediction with iterative denoising.

Following prior diffusion-based neural combinatorial optimization~\citep{sun2023difusco,li2023t2t,li2024fast,wang2025efficient}, we adopt discrete diffusion with $x_0$-prediction.
During training, a categorical forward process corrupts $x_0$ into $x_t$, and the model learns to predict the clean relation label at any noise level.
During inference, we start from a random binary relation matrix and use consistency-style multistep sampling~\citep{song2023consistency,li2024fast,wang2025efficient} to repeatedly predict, sample, and re-noise the clean representation:
\begin{equation}
\label{eq:diffusion_inference}
\begin{aligned}
\hat{x}_0^{(k)}
&=
\operatorname{softmax}
\bigl(f_\theta(x_{t_k},t_k,\mathcal{I})\bigr)_1, \\
\tilde{x}_0^{(k)}
&\sim
\operatorname{Bernoulli}\bigl(\hat{x}_0^{(k)}\bigr), \\
x_{t_{k+1}}
&\sim
q\bigl(x_{t_{k+1}}\mid\tilde{x}_0^{(k)}\bigr).
\end{aligned}
\end{equation}
Because every $\hat{x}_0^{(k)}$ remains in the heatmap space, predictions from selected refinement steps can be directly processed by the same decoding strategy.
The categorical forward process, training objective, and additional inference details are provided in Appendix~\ref{app:diffusion_details}.

\subsection{Denoising Network Architecture} \label{sec:net_arc}

Since the prediction target is an operation relation heatmap, the denoising network must explicitly represent and update directed relations between operations.
We therefore build an edge-aware Transformer that jointly maintains operation embeddings and directed edge embeddings.

\paragraph{Inputs and conditioning.}
Following ReSched~\citep{xiaoresched}, we adopt a minimalist design philosophy for instance inputs and apply the same principle to diffusion conditioning.
Each operation node uses its processing time as its sole raw feature, and each directed edge uses a single categorical feature describing its structural relation.
The relation types and graph connectivity are detailed in Appendix~\ref{app:input_relation_encoding}.
For diffusion conditioning, we incorporate the noisy latent $x_t$ into the initial directed edge representations and add a sinusoidal embedding of the diffusion step $t$ to the edge embeddings at each encoder layer (Appendix~\ref{app:diffusion_conditioning}).

\paragraph{Edge-aware relation refinement.}
Given operation embeddings $h_i,h_j$ and a directed edge embedding $e_{ij}$, the node attention score is modulated by an edge-conditioned gate:
\begin{equation}
\label{eq:edge_conditioned_attention}
\begin{aligned}
a_{ij} &= W_Qh_i+W_Kh_j,\\
\alpha_{ij}
&=
\operatorname{softmax}_{j}
\left(a_{ij}+W_a g_\theta(a_{ij},e_{ij})\right).
\end{aligned}
\end{equation}
Here, $g_\theta$ combines the node attention score with the current directed edge state, allowing both operation and edge embeddings to be updated; complete layer equations are provided in Appendix~\ref{app:edge_conditioned_attention}.
Edge transpose further gives $i\rightarrow j$ direct access to its competing reverse relation $j\rightarrow i$~\citep{yi2026radar}.
The final edge embeddings are projected through a shared $1\times1$ convolution to produce $\hat{x}_0$.

\paragraph{Method summary.}
DiffuSchEd separates latent solution refinement from feasibility enforcement.
In our graph-based instantiation, the operation relation encoding defines a complete solution representation; the training objective guides which relations to emphasize, the edge-aware Transformer parameterizes their refinement, and diffusion turns this mapping into an iterative process without maintaining intermediate feasible schedules.
The decoding strategy is applied only to selected heatmaps to enforce scheduling constraints and recover feasible solutions.
Consequently, neural computation can be scaled in latent space without repeated scheduling environment interactions.

\section{Experiments}
\subsection{Experimental Setup}
To align the training scale with TBGAT~\citep{TBGAT}, a representative improvement method, we train a single DiffuSchEd model on mixed-size synthetic Taillard instances up to $30\times15$.
We first train DiffuSchEd on labels generated by CP-SAT with a time limit of 1,800\,s per instance. 
To assess DiffuSchEd's robustness across label sources and evaluate performance under a smaller labeling budget, we relabel the same instances with Tabu Search~\citep{HTSFP} (300\,s limit per instance) and train a separate model under the same training protocol.
We evaluate both models on eight public JSSP benchmarks with instances up to $100\times20$.
Baselines include classical priority dispatching rules, neural construction methods (L2D~\citep{L2D}, SLIM~\citep{SLIM}, and BOPO~\citep{liao2025bopo}) and neural improvement methods (L2S~\citep{L2S} and TBGAT~\citep{TBGAT}).
DiffuSchEd$_{30\text{--}200}$ uses one trajectory with 30, 100, or 200 size-dependent denoising steps, whereas DiffuSchEd$_{1000}$ uses parallel trajectories under approximately 1,000 denoising steps per instance.
Complete data generation, label generation, training, validation, and inference settings are provided in Appendix~\ref{app:experimental_details}.

\subsection{Performance on Open Benchmark}
\begin{table*}[t]
\centering
\caption{Results on JSSP open benchmark}
\label{tab:jssp_open}
\scriptsize
\setlength{\tabcolsep}{3pt}

\resizebox{\textwidth}{!}{
\begin{tabular}{ccc|cccccccc|ccc|ccc|cc|c}
\toprule
\multirow{2}{*}{\textbf{Type}} 
& \multirow{2}{*}{\textbf{Mode}}
& \multirow{2}{*}{\textbf{Method}}
& \multicolumn{8}{c|}{\textbf{Taillard}}
& \multicolumn{3}{c|}{\textbf{SWV}}
& \multicolumn{3}{c|}{\textbf{FT}}
& \multicolumn{2}{c|}{\textbf{ABZ}}
& \multicolumn{1}{c}{\textbf{ORB}} \\
&&&
$15\times15$ & $20\times15$ & $20\times20$ & $30\times15$ & $30\times20$ & $50\times15$ & $50\times20$ & $100\times20$
& $20\times10$ & $20\times15$ & $50\times10$
& $6\times6$ & $10\times10$ & $20\times5$
& $10\times10$ & $20\times15$
& $10\times10$ \\
\midrule

\multirow{3}{*}{\rotatebox[origin=c]{90}{PDRs}}
&  & SPT & 27.0\% & 32.3\% & 28.3\% & 35.0\% & 33.4\% & 24.0\% & 25.6\% & 14.0\% & 27.1\% & 30.3\% & 14.5\% & 60.0\% & 15.5\% & 8.8\% & 12.9\% & 28.5\% & 25.23\% \\
&  & MWR & 19.2\% & 23.2\% & 21.8\% & 24.3\% & 24.8\% & 16.1\% & 17.6\% & 8.5\% & 34.0\% & 33.5\% & 23.1\% & 10.9\% & 19.1\% & 28.8\% & 7.8\% & 22.7\% & 25.1\% \\
&  & MOR & 20.3\% & 24.0\% & 19.8\% & 21.5\% & 24.4\% & 16.3\% & 17.5\% & 8.3\% & 44.1\% & 39.2\% & 30.0\% & 23.6\% & 33.0\% & 37.4\% & 12.9\% & 22.2\% & 24.0\% \\
\midrule
\midrule

\multirow{8}{*}{\rotatebox[origin=c]{90}{Construction}}
& \multirow{3}{*}{\rotatebox[origin=c]{90}{Greedy}}
& L2D  & 24.7\% & 30.0\% & 28.8\% & 30.5\% & 32.9\% & 20.0\% & 23.9\% & 12.9\% & 41.4\% & 40.6\% & 30.8\% & 14.5\% & 21.0\% & 36.3\% & 14.8\% & 24.9\% & 31.8\% \\
& & SLIM & 13.8\% & 15.0\% & 15.2\% & 17.1\% & 18.5\% & 10.1\% & 11.6\% & 5.8\% & - & - & - & - & - & - & - & - & - \\
& & BOPO & 13.6\% & 14.3\% & 15.1\% & 16.6\% & 17.1\% & 9.8\% & 11.8\% & 4.9\% & - & - & - & - & - & - & - & - & - \\
\cmidrule(lr){2-20}
& \multirow{5}{*}{\rotatebox[origin=c]{90}{Sample}}
& L2D$_{128}$  & 17.1\% & 23.7\% & 22.6\% & 24.4\% & 28.4\% & 17.1\% & 20.4\% & 13.3\% & - & - & - & - & - & - & - & - & - \\
& & SLIM$_{128}$ & 7.2\% & 9.3\% & 10.0\% & 11.0\% & 13.4\% & 5.5\% & 8.4\% & 2.3\% & - & - & - & - & - & - & - & - & - \\
& & SLIM$_{512}$ & 6.5\% & 8.8\% & 9.0\% & 10.6\% & 12.7\% & 4.9\% & 7.6\% & 2.1\% & - & - & - & - & - & - & - & - & - \\
& & BOPO$_{128}$ & 7.1\% & 9.0\% & 9.8\% & 11.0\% & 13.3\% & 5.8\% & 8.0\% & 1.8\% & 12.7\%\textsuperscript{*} & 14.2\%\textsuperscript{*} & 8.8\%\textsuperscript{*} & 3.6\%\textsuperscript{*} & 4.1\%\textsuperscript{*} & 5.7\%\textsuperscript{*} & 3.0\%\textsuperscript{*} & 10.4\%\textsuperscript{*} & 5.1\%\textsuperscript{*} \\
& & BOPO$_{512}$ & 6.3\% & 8.3\% & 9.1\% & 10.3\% & 12.2\% & 4.9\% & 7.4\% & 1.4\% & 11.7\%\textsuperscript{*} & 12.9\%\textsuperscript{*} & 8.4\%\textsuperscript{*} & 3.6\%\textsuperscript{*} & 3.5\%\textsuperscript{*} & 3.3\%\textsuperscript{*} & 2.6\%\textsuperscript{*} & 9.6\%\textsuperscript{*} & 3.9\%\textsuperscript{*} \\
\midrule
\midrule

\multirow{8}{*}{\rotatebox[origin=c]{90}{Improvement}}
&  & L2S$_{500}$      & 9.3\% & 11.6\% & 12.4\% & 14.7\% & 17.5\% & 11.0\% & 13.0\% & 7.9\% & 29.6\% & 25.5\% & 21.4\% & \underline{\textbf{0.0\%}} & 9.9\% & 6.1\% & 2.8\% & 11.9\% & 8.2\% \\
&  & L2S$_{5k}$       & 6.2\% & 8.3\% & 9.0\% & 9.0\% & 12.6\% & 4.6\% & 6.5\% & 3.0\% & 17.8\% & 17.0\% & 17.1\% & \underline{\textbf{0.0\%}} & 5.6\% & 1.1\% & 1.4\% & 8.6\% & 3.8\% \\
&  & TBGAT$_{500}$    & 8.0\% & 9.9\% & 10.0\% & 13.3\% & 16.4\% & 9.6\% & 11.9\% & 6.4\% & 23.0\% & 23.7\% & 20.3\% & \underline{\textbf{0.0\%}} & 5.2\% & 2.7\% & \textbf{1.1\%} & 11.8\% & 7.0\% \\
&  & TBGAT$_{5k}$     & 4.6\% & 6.3\% & 7.0\% & 6.8\% & 9.7\% & 2.6\% & 5.0\% & 1.2\% & 11.1\% & 15.7\% & 14.5\% & \underline{\textbf{0.0\%}} & 2.9\% & \underline{\textbf{0.0\%}} & \underline{\textbf{0.8\%}} & \underline{\textbf{6.6\%}} & 4.5\% \\
&  & DiffuSchEd$_{30\text{--}200}^{\text{CP-SAT}}$  & 5.4\% & 6.1\% & 6.8\% & 6.8\% & 9.1\% & 1.5\% & 3.4\% & 2.5\% & 8.9\% & 10.5\% & 4.9\% & 1.1\% & 5.5\% & 3.4\% & 5.5\% & 11.6\% & 4.7\% \\[0.35ex]
&  & DiffuSchEd$_{1000}^{\text{CP-SAT}}$ & \textbf{2.9\%} & \textbf{3.3\%} & \textbf{4.1\%} & \textbf{4.4\%} & \textbf{6.7\%} & 0.6\% & 2.2\% & 1.6\% & \textbf{5.3\%} & \textbf{6.7\%} & \textbf{3.8\%} & \underline{\textbf{0.0\%}} & \underline{\textbf{1.6\%}} & \underline{\textbf{0.0\%}} & 3.0\% & 8.3\% & \underline{\textbf{1.7\%}} \\[0.35ex]
&  & DiffuSchEd$_{30\text{--}200}^{\text{Tabu}}$ & 4.9\% & 4.9\% & 5.8\% & 4.6\% & \textbf{6.7\%} & \textbf{0.2\%} & \textbf{0.9\%} & \textbf{0.2\%} & 8.0\% & 8.0\% & \textbf{3.8\%} & \textbf{0.9\%} & 5.5\% & 2.3\% & 6.4\% & 10.4\% & 4.9\% \\[0.35ex]
&  & DiffuSchEd$_{1000}^{\text{Tabu}}$ & \underline{\textbf{2.2\%}} & \underline{\textbf{2.9\%}} & \underline{\textbf{3.2\%}} & \underline{\textbf{2.6\%}} & \underline{\textbf{4.4\%}} & \underline{\textbf{0.0\%}} & \underline{\textbf{0.3\%}} & \underline{\textbf{0.0\%}} & \underline{\textbf{4.7\%}} & \underline{\textbf{4.8\%}} & \underline{\textbf{2.8\%}} & \underline{\textbf{0.0\%}} & \textbf{2.5\%} & \textbf{0.7\%} & 3.1\% & \textbf{6.9\%} & \textbf{1.8\%} \\

\bottomrule
\end{tabular}
}

\resizebox{\textwidth}{!}{
\begin{tabular}{ccc|cccccccc|cccccccc|c}
\toprule
\multirow{2}{*}{\textbf{Type}} 
& \multirow{2}{*}{\textbf{Mode}}
& \multirow{2}{*}{\textbf{Method}}
& \multicolumn{8}{c|}{\textbf{DMU}}
& \multicolumn{8}{c|}{\textbf{LA}}
& \multicolumn{1}{c}{\textbf{YN}} \\
&&&
$20\times15$ & $20\times20$ & $30\times15$ & $30\times20$ & $40\times15$ & $40\times20$ & $50\times15$ & $50\times20$
& $10\times5$ & $10\times10$ & $15\times5$ & $15\times10$ & $15\times15$ & $20\times5$ & $20\times10$ & $30\times10$
& $20\times20$ \\
\midrule

\multirow{3}{*}{\rotatebox[origin=c]{90}{PDRs}}
&  & SPT & 27.9\% & 33.2\% & 31.2\% & 34.4\% & 25.3\% & 33.8\% & 24.3\% & 30.0\% & 14.8\% & 15.7\% & 14.9\% & 28.7\% & 25.8\% & 16.3\% & 36.9\% & 16.6\% & 30.6\% \\
&  & MWR & 28.6\% & 26.8\% & 31.8\% & 31.5\% & 26.9\% & 32.6\% & 26.9\% & 30.2\% & 15.9\% & 12.2\% & 5.5\% & 17.8\% & 18.2\% & 5.2\% & 17.9\% & 9.2\% & 18.3\% \\
&  & MOR & 30.8\% & 28.8\% & 36.2\% & 32.7\% & 33.6\% & 36.0\% & 35.1\% & 37.2\% & 14.6\% & 11.9\% & 5.0\% & 23.4\% & 18.6\% & 6.7\% & 21.9\% & 7.7\% & 18.3\% \\
\midrule
\midrule

\multirow{8}{*}{\rotatebox[origin=c]{90}{Construction}}
& \multirow{3}{*}{\rotatebox[origin=c]{90}{Greedy}}
& L2D  & 39.0\% & 37.7\% & 42.0\% & 39.7\% & 35.6\% & 39.6\% & 36.5\% & 39.5\% & 14.3\% & 21.9\% & 5.5\% & 24.7\% & 27.1\% & 4.2\% & 24.7\% & 8.4\% & 22.1\% \\
& & SLIM & 18.0\% & 19.4\% & 21.8\% & 25.7\% & 17.5\% & 22.2\% & 15.7\% & 22.4\% & 9.3\% & 8.9\% & 2.6\% & 11.6\% & 13.6\% & 2.1\% & 12.1\% & 2.0\% & - \\
& & BOPO & 17.5\% & 20.3\% & 19.1\% & 25.6\% & 15.9\% & 22.3\% & 14.5\% & 25.2\% & 6.0\% & 8.2\% & 1.1\% & 11.0\% & 12.2\% & 0.4\% & 12.2\% & 2.4\% & - \\
\cmidrule(lr){2-20}
& \multirow{5}{*}{\rotatebox[origin=c]{90}{Sample}}
& L2D$_{128}$  & 29.3\% & 27.1\% & 34.0\% & 33.6\% & 31.5\% & 35.8\% & 32.7\% & 36.1\% & 8.8\% & 10.4\% & 2.8\% & 16.2\% & 17.4\% & 3.1\% & 18.3\% & 6.8\% & - \\
& & SLIM$_{128}$ & 12.0\% & 13.5\% & 14.4\% & 17.1\% & 11.7\% & 16.0\% & 11.2\% & 15.8\% & 1.9\% & 3.1\% & \underline{\textbf{0.0\%}} & 5.2\% & 6.8\% & \underline{\textbf{0.0\%}} & 6.9\% & \underline{\textbf{0.0\%}} & - \\
& & SLIM$_{512}$ & 11.3\% & 12.3\% & 14.0\% & 15.8\% & 10.9\% & 14.8\% & 10.6\% & 15.0\% & 1.1\% & 2.5\% & \underline{\textbf{0.0\%}} & 5.0\% & 5.6\% & \underline{\textbf{0.0\%}} & 5.6\% & \underline{\textbf{0.0\%}} & - \\
& & BOPO$_{128}$ & 11.2\% & 12.7\% & 13.9\% & 16.5\% & 11.4\% & 16.7\% & 11.2\% & 16.5\% & 2.7\% & 2.3\% & \underline{\textbf{0.0\%}} & 5.8\% & 6.5\% & \underline{\textbf{0.0\%}} & 5.9\% & \underline{\textbf{0.0\%}} & 11.0\%\textsuperscript{*} \\
& & BOPO$_{512}$ & 10.4\% & 11.8\% & 12.9\% & 15.5\% & 10.9\% & 15.9\% & 10.4\% & 15.5\% & 2.1\% & 2.1\% & \underline{\textbf{0.0\%}} & 4.9\% & 4.9\% & \underline{\textbf{0.0\%}} & 4.6\% & \underline{\textbf{0.0\%}} & 9.0\%\textsuperscript{*} \\
\midrule
\midrule

\multirow{8}{*}{\rotatebox[origin=c]{90}{Improvement}}
&  & L2S$_{500}$      & - & - & - & - & - & - & - & - & 2.1\% & 4.4\% & \underline{\textbf{0.0\%}} & 6.4\% & 7.3\% & \underline{\textbf{0.0\%}} & 7.0\% & \textbf{0.2\%} & 12.4\% \\
&  & L2S$_{5k}$       & - & - & - & - & - & - & - & - & 1.8\% & \textbf{0.9\%} & \underline{\textbf{0.0\%}} & 3.4\% & 5.9\% & \underline{\textbf{0.0\%}} & 2.6\% & \underline{\textbf{0.0\%}} & 8.7\% \\
&  & TBGAT$_{500}$    & 22.2\%\textsuperscript{*} & 20.6\%\textsuperscript{*} & 26.5\%\textsuperscript{*} & 27.7\%\textsuperscript{*} & 26.1\%\textsuperscript{*} & 29.6\%\textsuperscript{*} & 25.9\%\textsuperscript{*} & 32.2\%\textsuperscript{*} & 2.1\% & 1.8\% & \underline{\textbf{0.0\%}} & 3.6\% & 5.5\% & \underline{\textbf{0.0\%}} & 5.0\% & \underline{\textbf{0.0\%}} & 9.6\% \\
&  & TBGAT$_{5k}$     & 14.9\%\textsuperscript{*} & 15.8\%\textsuperscript{*} & 19.4\%\textsuperscript{*} & 21.2\%\textsuperscript{*} & 19.4\%\textsuperscript{*} & 23.1\%\textsuperscript{*} & 20.1\%\textsuperscript{*} & 24.5\%\textsuperscript{*} & 1.5\% & 1.4\% & \underline{\textbf{0.0\%}} & \textbf{2.4\%} & 4.4\% & \underline{\textbf{0.0\%}} & 2.1\% & \underline{\textbf{0.0\%}} & \textbf{5.7\%} \\
&  & DiffuSchEd$_{30\text{--}200}^{\text{CP-SAT}}$  & 8.3\% & 8.5\% & 10.5\% & 11.8\% & 8.8\% & 12.1\% & 8.3\% & 10.0\% & 2.6\% & 3.1\% & 0.3\% & 3.6\% & 4.4\% & 0.5\% & 3.9\% & 0.8\% & 9.3\% \\[0.35ex]
&  & DiffuSchEd$_{1000}^{\text{CP-SAT}}$ & \textbf{5.6\%} & \textbf{5.6\%} & \textbf{7.6\%} & 8.8\% & 6.6\% & 9.5\% & 7.1\% & 8.3\% & \textbf{0.2\%} & 1.0\% & \underline{\textbf{0.0\%}} & \underline{\textbf{1.4\%}} & \textbf{2.1\%} & \underline{\textbf{0.0\%}} & \textbf{1.7\%} & \underline{\textbf{0.0\%}} & 6.0\% \\[0.35ex]
&  & DiffuSchEd$_{30\text{--}200}^{\text{Tabu}}$ & 6.8\% & 6.8\% & 7.7\% & \textbf{8.6\%} & \textbf{6.5\%} & \textbf{8.5\%} & \textbf{5.7\%} & \textbf{8.2\%} & 2.2\% & 3.4\% & 0.4\% & 3.5\% & 4.4\% & \textbf{0.1\%} & 3.4\% & \textbf{0.2\%} & 8.1\% \\[0.35ex]
&  & DiffuSchEd$_{1000}^{\text{Tabu}}$ & \underline{\textbf{4.2\%}} & \underline{\textbf{4.2\%}} & \underline{\textbf{5.2\%}} & \underline{\textbf{6.0\%}} & \underline{\textbf{4.6\%}} & \underline{\textbf{6.1\%}} & \underline{\textbf{4.5\%}} & \underline{\textbf{6.9\%}} & \underline{\textbf{0.1\%}} & \underline{\textbf{0.6\%}} & \textbf{0.1\%} & \underline{\textbf{1.4\%}} & \underline{\textbf{1.6\%}} & \underline{\textbf{0.0\%}} & \underline{\textbf{1.2\%}} & \underline{\textbf{0.0\%}} & \underline{\textbf{5.1\%}} \\

\bottomrule
\end{tabular}
}

\vspace{0.3em}

\begin{minipage}{0.98\textwidth}
\footnotesize
All values denote instance-wise average optimality gaps.\footnotemark{}
Lower values are better. 
The best results are bold and underlined; the second-best results are bold.
CP-SAT and Tabu identify the source of the DiffuSchEd training labels.
``-'' indicates that the result is unavailable.
Results marked with \textsuperscript{*} were obtained from our own evaluations using the open-source code released by the corresponding work.
\end{minipage}

\vspace{0.3em}

\end{table*}

Table~\ref{tab:jssp_open} reports the average optimality gaps over instances from standard JSSP open benchmarks. Overall, DiffuSchEd achieves strong performance across benchmark families and problem sizes: DiffuSchEd$_{1000}$ ranks first in 32 of the 34 evaluated settings. 
Notably, the single model trained on instances up to $30\times15$ generalizes to unseen benchmark distributions and substantially larger instances, including $50\times20$ and $100\times20$. 
DiffuSchEd$_{1000}$ also outperforms all three classical PDRs in all 34 settings, demonstrating the advantage of learning and refining complete representations of operation relations over relying on manually designed dispatching rules. Compared with neural construction methods, DiffuSchEd$_{30\text{--}200}$ uses only one diffusion trajectory but outperforms BOPO$_{512}$ in 25 of the 34 settings, despite BOPO sampling 512 construction trajectories. 
This shows that latent space refinement is competitive with extensive sampling of sequential construction trajectories.

DiffuSchEd can be viewed as an improvement method in a broad sense, since each denoising step conditions on the preceding latent representation and iteratively refines the represented solution. 
The key distinction lies in where the improvement is performed. 
Existing methods such as L2S and TBGAT move between feasible solutions by repeatedly applying predefined local moves, and therefore enforce the scheduling constraints at every improvement step. 
In contrast, DiffuSchEd refines representations in latent space and enforces feasibility only when decoding selected representations. Its intermediate representations are not required to correspond to feasible schedules, thereby relaxing the scheduling constraints during refinement and enforcing feasibility only through decoding. 
Under approximately 1,000 denoising network evaluations, DiffuSchEd$_{1000}$ outperforms or ties TBGAT$_{5k}$ in 32 of the 34 evaluated settings. Finally, DiffuSchEd$_{1000}$ improves upon DiffuSchEd$_{30\text{--}200}$ with one trajectory in all 34 settings, showing that additional parallel diffusion trajectories consistently improve solution quality.
Replacing CP-SAT labels with Tabu labels reduces the mean gap by 1.28\% and 1.53\% across the two inference settings, 
suggesting that DiffuSchEd is robust to the change in label source under a smaller labeling budget.

\footnotetext{We use the best-known makespans for DMU as of January 2026 (\url{https://optimizizer.com/DMU.php}) and TBGAT's reference makespans~\citep{TBGAT} for all other benchmarks.}

\subsection{Decoding Strategy Comparison}

We compare two operation sequence strategies and two schedule generation schemes.\footnote{Unless otherwise stated, subsequent experiments use models trained on CP-SAT labels.} \emph{maxprob} denotes the operation sequence construction introduced in Sec.~\ref{sec:sol_enc}, which globally exploits the complete operation relation heatmap, whereas \emph{greedy} adapts the stepwise selection rule of neural construction methods by repeatedly selecting the highest-scoring available operation. \emph{insert} places each operation in its earliest feasible idle interval, whereas \emph{append} extends the current machine schedule without exploiting earlier idle intervals~\citep{artigues2005schedule,giffler1960algorithms}. Combining them yields four variants, with \emph{maxprob+insert} as the complete decoding strategy.
To isolate the contributions of the two components, we conduct a controlled crossed comparison on Taillard $15\times15$ instances under the DiffuSchEd$_{1000}$ setting. Further implementation and aggregation details are provided in Appendix~\ref{app:decoding_comparison}.

\begin{figure}[t]
    \centering
    \includegraphics[width=0.99\columnwidth]{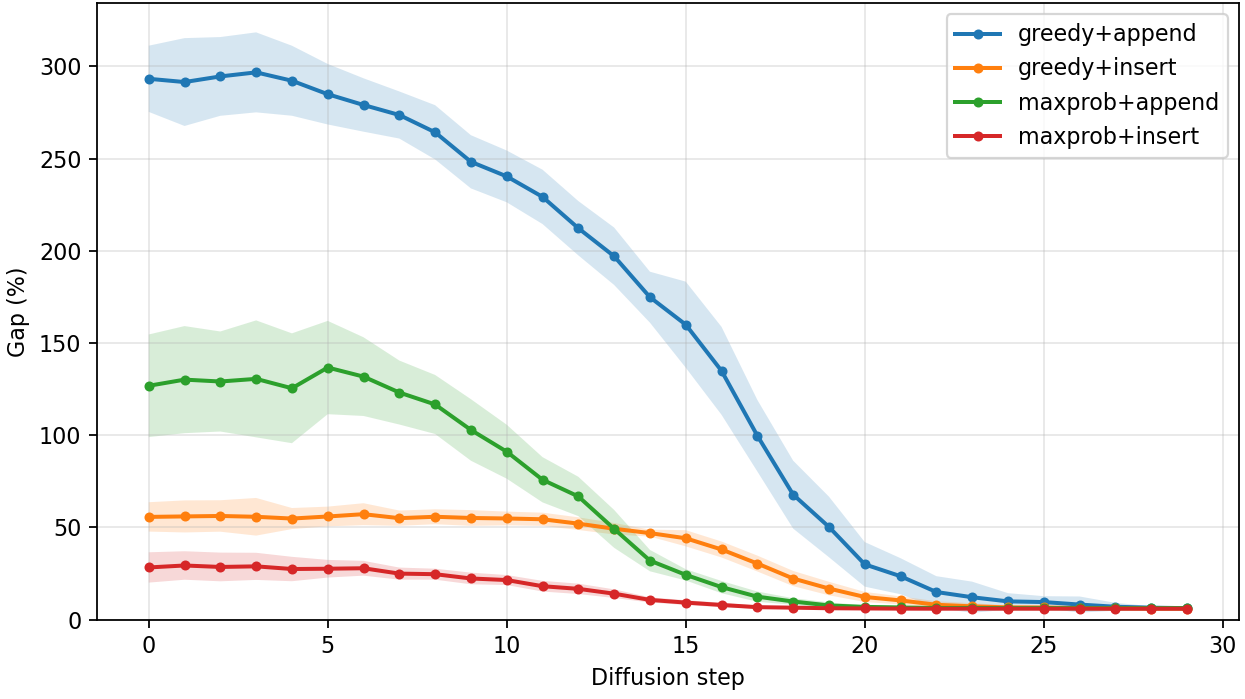}
    \caption{Comparison of decoding variants on Taillard $15\times15$ throughout the diffusion process. Lower optimality gaps are better.}
    \label{fig:decoder_comparison}
\end{figure}

Figure~\ref{fig:decoder_comparison} shows that both components contribute to decoding quality. With the other component fixed, \emph{insert} consistently outperforms \emph{append}, while \emph{maxprob} consistently outperforms \emph{greedy}. Their advantages are largest during the early and intermediate diffusion steps and narrow as the heatmaps become more informative. 
Table~\ref{tab:decode_comparison} extends this comparison to the machine orders produced by \emph{greedy+append} and \emph{maxprob+insert} from identical heatmaps, with machine adjacency overlap measured relative to \emph{greedy+append} at each step.
At the first denoising step, \emph{maxprob+insert} compensates for the weak heatmap, producing a schedule that differs from \emph{greedy+append} in 85\% of machine adjacencies and reducing the gap by 278.8\%. At the final step, it yields a slightly different machine order and reduces the gap by only 0.3\%.
This trend reveals a complementary relationship between the neural component and the decoding strategy: stronger decoding heuristics compensate for a less refined heatmap, whereas better heatmaps reduce the dependence on heuristic guidance. Thus, Fig.~\ref{fig:decoder_comparison} empirically supports the interaction illustrated in Fig.~\ref{fig:framework}, showing that final solution quality is jointly determined by the predicted operation relation heatmap and the decoding strategy that maps it to a feasible solution space.

\begin{table}[t]
\centering
\caption{Decoding results on Taillard $15\times15$. }
\label{tab:decode_comparison}
\footnotesize
\setlength{\tabcolsep}{2pt}
\begin{tabular*}{\columnwidth}{@{\extracolsep{\fill}}cc|rrrr@{}}
\toprule
\multirow{2}{*}[-3pt]{\shortstack{\textbf{Decoding}\\\textbf{Combination}}}
& \multirow{2}{*}[-3pt]{\textbf{Metric (\%)}}
& \multicolumn{4}{c}{\textbf{Diffusion step (1-based)}} \\
\cmidrule(lr){3-6}
& & \multicolumn{1}{c}{1} & \multicolumn{1}{c}{10} & \multicolumn{1}{c}{20} & \multicolumn{1}{c@{}}{30} \\
\midrule
\multirow{2}{*}{\emph{greedy+append}}
 & Gap     & 306.1 & 262.9 & 50.2 & 6.3 \\
 & Overlap & 100.0 & 100.0 & 100.0 & 100.0 \\
\midrule
\multirow{2}{*}{\emph{maxprob+insert}}
 & Gap     & 27.3 & 24.7 & 6.5 & 6.0 \\
 & Overlap & 15.0 & 20.2 & 79.3 & 92.2 \\
\bottomrule
\end{tabular*}
\end{table}

\subsection{Runtime and Environment Interaction}

We compare BOPO, TBGAT, and DiffuSchEd on FT $6\times6$, Taillard $20\times20$, and DMU $50\times20$.
Table~\ref{tab:runtime_breakdown} reports runtimes, gaps, and the fractions of time spent on neural computation (\emph{Net.}) and scheduling-related procedures (\emph{Env.}).
Appendix~\ref{app:matched_time_budgets} details the timing protocol.

\begin{table}[t]
\centering
\caption{Runtime breakdown and solution quality on representative JSSP benchmarks.\protect\footnotemark}
\label{tab:runtime_breakdown}
\scriptsize
\setlength{\tabcolsep}{1.4pt}

\resizebox{\columnwidth}{!}{
\begin{tabular}{cc|cccccc}
\toprule
\multirow{2}{*}{\textbf{Dataset}}
& \multirow{2}{*}{\textbf{Metric}}
& \multicolumn{6}{c}{\textbf{Method}} \\
\cmidrule(lr){3-8}
& & \textbf{BOPO$_{128}$}
& \textbf{BOPO$_{512}$}
& \textbf{TBGAT$_{500}$}
& \textbf{TBGAT$_{5k}$}
& \textbf{DiffuSchEd$_{30\text{--}100}$}
& \textbf{DiffuSchEd$_{1000}$} \\
\midrule

\multirow{4}{*}{\textbf{FT} $6{\times}6$}
& Net. (\%)
& 3.2+18.3
& 3.0+23.5
& 45.8
& 50.8
& 97.7
& 80.8 \\
& Env. (\%)
& 78.5
& 73.5
& 51.5
& 47.9
& 1.5+0.9
& 11.3+7.9 \\
& Time
& \textbf{0.1\,s}
& \textbf{0.1\,s}
& 8.5\,s
& 1.6\,min
& 0.3\,s
& 0.5\,s \\
& Gap (\%)
& 3.6
& 3.6
& 1.8
& \textbf{0.0}
& 3.7
& \textbf{0.0} \\
\midrule

\multirow{4}{*}{\textbf{TA} $20{\times}20$}
& Net. (\%)
& 0.3+19.4
& 0.3+27.2
& 32.9
& 34.1
& 94.1
& 96.0 \\
& Env. (\%)
& 80.3
& 72.6
& 65.9
& 64.9
& 3.4+2.5
& 2.2+1.8 \\
& Time
& \textbf{0.8\,s}
& \textbf{0.8\,s}
& 21.6\,s
& 3.6\,min
& 1.2\,s
& 33.4\,s \\
& Gap (\%)
& 9.7
& 8.8
& 14.6
& 11.3
& 6.9
& \textbf{3.8} \\
\midrule

\multirow{4}{*}{\textbf{DMU} $50{\times}20$}
& Net. (\%)
& 0.2+19.6
& 0.1+32.8
& 22.1
& 23.3
& 95.5
& 95.8 \\
& Env. (\%)
& 80.2
& 67.1
& 76.9
& 76.1
& 3.1+1.5
& 2.6+1.7 \\
& Time
& \textbf{2.0\,s}
& 2.2\,s
& 44.0\,s
& 7.3\,min
& 23.1\,s
& 3.6\,min \\
& Gap (\%)
& 17.2
& 16.0
& 31.5
& 24.8
& 9.2
& \textbf{7.8} \\

\bottomrule
\end{tabular}
}

\vspace{0.2em}

\begin{minipage}{\columnwidth}
\footnotesize
Net. and Env. denote percentages of the total runtime; ``+'' separates
individually recorded components. Time is reported in seconds (s) or minutes (min). The best time and gap for each dataset are
highlighted in bold. Communication and residual coordination overhead are not
assigned to either Net. or Env.; the reported percentages may therefore not sum exactly to
100\%.
\end{minipage}

\end{table}

\footnotetext{Table~\ref{tab:jssp_open} uses published baseline gaps where available.
Here, we re-evaluate BOPO and TBGAT using their released checkpoints, so their reported gaps differ between the two tables.}
\begin{table}[t]
\centering
\caption{Comparison of model size and inference-time computation.}
\label{tab:model_complexity}
\scriptsize
\setlength{\tabcolsep}{2pt}

\resizebox{\columnwidth}{!}{
\begin{tabular}{c|cc|cc|c}
\toprule
\multirow{2}{*}{\textbf{Method}}
& \multicolumn{2}{c|}{\textbf{Parameters}}
& \multicolumn{2}{c|}{\textbf{Calls}}
& \multirow{2}{*}{\shortstack{\textbf{Online env.}\\\textbf{interactions}}} \\
\cmidrule(lr){2-3}\cmidrule(lr){4-5}
& \textbf{Encoder}
& \textbf{Decoder}
& \textbf{Encoder}
& \textbf{Decoder}
& \\
\midrule

BOPO
& 0.16M
& 0.19M
& 1
& \(N\)-1
& \(N\) \\

TBGAT
& 0
& 0.61M
& 0
& \shortstack{Improvement\\steps}
& \shortstack{Improvement\\steps} \\

DiffuSchEd
& 0.47M
& 0
& \shortstack{Diffusion\\steps}
& 0
& 0 \\

\bottomrule
\end{tabular}
}

\vspace{0.2em}

\begin{minipage}{\columnwidth}
\footnotesize
\(N\) denotes the number of operations in an instance.
\end{minipage}

\end{table}

Tables~\ref{tab:runtime_breakdown} and~\ref{tab:model_complexity} first show the computational advantage of the encoder-decoder construction framework. BOPO is the fastest method on all three sizes because its encoder is evaluated only once and the encoded instance representation is reused by a lightweight decoder. Increasing parallel trajectories provides modest quality improvements with little additional runtime. However, each construction trajectory is limited to one encoder call and $N-1$ decoder calls, without revising earlier decisions. Additional computation is therefore introduced mainly through parallel sampling rather than deeper refinement of the same solution.

Solution space improvement removes this fixed construction depth and allows TBGAT to trade runtime for quality through additional improvement steps. However, both construction and existing improvement methods repeatedly interleave neural inference with procedures involving the scheduling environment, which account for $47.9\%$--$80.3\%$ of their total runtime. On the large DMU $50\times20$ instances, this proportion reaches $80.2\%$ for BOPO and remains above $76\%$ for TBGAT. This cost is particularly important in scheduling, where these procedures must handle precedence, machine capacity, and operation timing constraints.

DiffuSchEd instead scales computation for improvement by decoupling diffusion refinement from online environment interactions. BOPO remains faster in absolute runtime, but DiffuSchEd$_{30\text{--}100}$ achieves lower gaps on the medium and large instances while remaining substantially faster than TBGAT, and DiffuSchEd$_{1000}$ obtains the best or tied best gap on all three sizes. Its diffusion steps and parallel trajectories can be adjusted without introducing online environment interactions, while the number of decoded heatmaps provides an additional control over runtime. This is achieved with a compact neural component in which each node and edge is initialized from only one raw feature, as described in Sec.~\ref{sec:net_arc}. In the scheduling setting, these results show that latent refinement provides a practical way to increase neural computation for solution improvement without repeatedly invoking environment procedures for constraint enforcement. To further examine the trade-off between solution quality and runtime, we compare DiffuSchEd with BOPO, TBGAT, and CP-SAT under comparable time budgets in Appendix~\ref{app:matched_time_budgets}.

\subsection{Ablation Study}

We conduct ablation experiments on six benchmark settings.
To separate neural contributions from heuristic assistance, we evaluate each variant with both the simplest decoding strategy, \emph{greedy+append}, and the complete strategy, \emph{maxprob+insert}.
\emph{Loss Function} replaces PEW-BCE with standard BCE, and \emph{Edge Transpose} removes direct access to the reverse edge at initialization.
\emph{w/o Diffusion Refinement} removes timestep conditioning and produces independent heatmaps from random binary edge inputs.
\footnote{We retain random edge inputs to preserve the edge input embedding layer and enable diverse candidate sampling through 30 independent heatmaps, matching DiffuSchEd's inference budget.}
Table~\ref{tab:ablation} reports mean gaps after retaining the best decoded schedule in each trajectory (30 diffusion steps), along with gap differences ($\Delta$) relative to DiffuSchEd.
Appendix~\ref{app:ablation_configuration} provides the full evaluation protocol and implementation details.

We first focus on the results obtained with the simplest decoding strategy, \emph{greedy+append}, which more directly expose the quality of the neural predictions. All three components contribute positively overall. Replacing PEW-BCE with standard BCE, removing edge transpose, and removing diffusion refinement increase Avg.\ $\Delta$ by 6.4\%, 4.7\%, and 300.3\%, respectively. PEW-BCE improves all six settings, while edge transpose improves five of them. The effects of PEW-BCE and edge transpose are relatively modest on Taillard $15\times15$, whose generation protocol and size are closer to the training distribution. Their benefits become more pronounced on LA $30\times10$, both DMU settings, and the larger Taillard $30\times20$, indicating that both designs improve the generalization of the learned operation relations across benchmark distributions and problem sizes.

Removing diffusion refinement causes the largest degradation under \emph{greedy+append}, even though the one-shot variant uses the same number of network evaluations as DiffuSchEd.
We include Taillard $15\times15$ in Table~\ref{tab:ablation} to connect this ablation with the refinement trajectory in Fig.~\ref{fig:decoder_comparison}.
On this setting, the one-shot variant yields a mean gap of 268.6\%, and DiffuSchEd's first prediction also yields a gap of about 300\%.
These high gaps illustrate the difficulty of predicting an informative heatmap from the initial random input in a single pass.
DiffuSchEd's gap then decreases over subsequent refinement steps.
Using \emph{maxprob+insert} reduces the average gap penalty ($\Delta$) of the ablated variant from 300.3\% to 21.6\%, showing that stronger decoding heuristics can substantially compensate for insufficient neural predictions. Nevertheless, the remaining gap confirms that decoding cannot replace diffusion refinement, further supporting the complementary roles of the neural component and the decoding strategy.

\definecolor{ablred}{RGB}{225,45,45}
\definecolor{ablgreen}{RGB}{0,175,80}

\begin{table}[t]
\centering
\caption{Ablation results using the complete decoding strategy (top) and the simplest decoding strategy (bottom). Avg.\ $\Delta$ averages the changes over the six settings.}
\label{tab:ablation}
\scriptsize
\setlength{\tabcolsep}{3pt}

\resizebox{\columnwidth}{!}{
\begin{tabular}{cr|cc|cc|cc|c}
\toprule

\multirow{2}{*}{\textbf{Ablation}} 
& \multirow{2}{*}{\textbf{}} 
& \multicolumn{2}{c|}{\textbf{LA}}
& \multicolumn{2}{c|}{\textbf{DMU}}
& \multicolumn{2}{c|}{\textbf{Taillard}} 
& \multirow{2}{*}{\textbf{Avg. $\Delta(\%)\downarrow$}} \\

&
& $10\times5$ & $30\times10$
& $20\times15$ & $20\times20$
& $15\times15$ & $30\times20$
&  \\

\midrule\midrule

\multirow{2}{*}{\textbf{DiffuSchEd}}
& Gap(\%)$\downarrow$      & 1.9 & \textbf{0.2} & \textbf{7.9} & \textbf{8.4} & \textbf{5.4} & \textbf{8.5} & \multirow{2}{*}{\textbf{0.0}} \\
& $\Delta(\%)\downarrow$  & 0.0 & 0.0 & 0.0 & 0.0 & 0.0 & 0.0 & \\

\midrule\midrule

\multirow{2}{*}{\textbf{Loss Function}}
& Gap(\%)$\downarrow$      & 2.3 & 6.1 & 12.7 & 12.1 & 5.9 & 14.8 & \multirow{2}{*}{\textcolor{ablred}{+3.6}} \\
& $\Delta(\%)\downarrow$  & \textcolor{ablred}{+0.4} & \textcolor{ablred}{+5.9} & \textcolor{ablred}{+4.8} & \textcolor{ablred}{+3.7} & \textcolor{ablred}{+0.6} & \textcolor{ablred}{+6.2} & \\

\cmidrule{1-9}

\multirow{2}{*}{\textbf{Edge Transpose}}
& Gap(\%)$\downarrow$      & \textbf{1.6} & 1.1 & 10.1 & 10.2 & 6.3 & 10.9 & \multirow{2}{*}{\textcolor{ablred}{+1.3}} \\
& $\Delta(\%)\downarrow$  & \textcolor{ablgreen}{-0.4} & \textcolor{ablred}{+0.8} & \textcolor{ablred}{+2.2} & \textcolor{ablred}{+1.9} & \textcolor{ablred}{+0.9} & \textcolor{ablred}{+2.4} & \\

\cmidrule{1-9}

\multirow{2}{*}{\textbf{w/o Diffusion Refinement}}
& Gap(\%)$\downarrow$      & 10.6 & 18.2 & 32.6 & 31.2 & 26.7 & 42.6 & \multirow{2}{*}{\textcolor{ablred}{+21.6}} \\
& $\Delta(\%)\downarrow$  & \textcolor{ablred}{+8.7} & \textcolor{ablred}{+18.0} & \textcolor{ablred}{+24.7} & \textcolor{ablred}{+22.8} & \textcolor{ablred}{+21.3} & \textcolor{ablred}{+34.1} & \\

\bottomrule
\end{tabular}
}

\vspace{0.6em}
\resizebox{\columnwidth}{!}{
\begin{tabular}{cr|cc|cc|cc|c}
\toprule

\multirow{2}{*}{\textbf{Ablation}} 
& \multirow{2}{*}{\textbf{}} 
& \multicolumn{2}{c|}{\textbf{LA}}
& \multicolumn{2}{c|}{\textbf{DMU}}
& \multicolumn{2}{c|}{\textbf{Taillard}} 
& \multirow{2}{*}{\textbf{Avg. $\Delta(\%)\downarrow$}} \\

&
& $10\times5$ & $30\times10$
& $20\times15$ & $20\times20$
& $15\times15$ & $30\times20$
&  \\

\midrule\midrule

\multirow{2}{*}{\textbf{DiffuSchEd}}
& Gap(\%)$\downarrow$      & 2.9 & \textbf{3.9} & \textbf{9.0} & \textbf{10.3} & \textbf{5.9} & \textbf{14.3} & \multirow{2}{*}{\textbf{0.0}} \\
& $\Delta(\%)\downarrow$  & 0.0 & 0.0 & 0.0 & 0.0 & 0.0 & 0.0 & \\

\midrule\midrule

\multirow{2}{*}{\textbf{Loss Function}}
& Gap(\%)$\downarrow$      & 5.2 & 22.8 & 16.0 & 14.7 & 6.6 & 19.3 & \multirow{2}{*}{\textcolor{ablred}{+6.4}} \\
& $\Delta(\%)\downarrow$  & \textcolor{ablred}{+2.2} & \textcolor{ablred}{+18.9} & \textcolor{ablred}{+7.0} & \textcolor{ablred}{+4.4} & \textcolor{ablred}{+0.6} & \textcolor{ablred}{+5.1} & \\

\cmidrule{1-9}

\multirow{2}{*}{\textbf{Edge Transpose}}
& Gap(\%)$\downarrow$      & \textbf{2.7} & 19.1 & 13.1 & 12.5 & 7.1 & 19.9 & \multirow{2}{*}{\textcolor{ablred}{+4.7}} \\
& $\Delta(\%)\downarrow$  & \textcolor{ablgreen}{-0.3} & \textcolor{ablred}{+15.1} & \textcolor{ablred}{+4.1} & \textcolor{ablred}{+2.2} & \textcolor{ablred}{+1.2} & \textcolor{ablred}{+5.7} & \\

\cmidrule{1-9}

\multirow{2}{*}{\textbf{w/o Diffusion Refinement}}
& Gap(\%)$\downarrow$      & 117.3 & 302.4 & 313.1 & 329.5 & 268.6 & 517.1 & \multirow{2}{*}{\textcolor{ablred}{+300.3}} \\
& $\Delta(\%)\downarrow$  & \textcolor{ablred}{+114.4} & \textcolor{ablred}{+298.5} & \textcolor{ablred}{+304.2} & \textcolor{ablred}{+319.1} & \textcolor{ablred}{+262.6} & \textcolor{ablred}{+502.8} & \\

\bottomrule
\end{tabular}
}

\vspace{0.2em}
\begin{minipage}{0.98\columnwidth}
\footnotesize
Avg.\ $\Delta$ denotes the mean change in Gap over the six benchmark settings.
\end{minipage}
\end{table}

\section{Conclusion}
In this paper, we proposed DiffuSchEd and formalized its underlying encoder-only framework for JSSP.
DiffuSchEd can be viewed as an improvement method in a broad sense, but differs from existing improvement methods that move between feasible solutions: it iteratively refines complete solution representations in a latent operation relation space, with feasibility enforced only during decoding. 
The encoder-only framework calls for the joint design of solution encoding, decoding strategy, and training objective.
Our graph-based instantiation combines disjunctive-graph encoding, a compatible decoding strategy, and a positive-edge weighted loss, and uses an edge-aware Transformer as the denoiser for discrete diffusion.
Experiments on public benchmarks show that DiffuSchEd outperforms classical dispatching rules and strong learning-based baselines from both paradigms. Further decoding, runtime, and ablation analyses validate 
the effectiveness of latent diffusion refinement in improving complete solution representations. In future, we will investigate large language model~\citep{zhang2026afl,zhang2026epicco,zhu2026autoseco} and world model~\citep{zhang2026llm,xu2026dream} to extend DiffuSchEd to other scheduling variants like FJSP and other COPs like bin packing problem.

\section*{Acknowledgments}
This research is supported by the National Research Foundation, Singapore under its AI Singapore Programme (AISG Award No: AISG3-RP-2022-031), and by the Singapore Ministry of Education (MOE) Academic Research Fund (AcRF) Tier 1 grant (Proposal ID: 26-SCIS-SMU-004).

\bibliography{aaai2027}

\clearpage  

\appendix

\section{Observations on Learning-based Scheduling Frameworks} \label{app:ex_frameworks}
Following the definitions in BQ-NCO~\citep{drakulic2023bq} and RELD~\citep{RELD}, we distinguish learning-based scheduling models according to whether the representations computed by an encoder are reused across autoregressive decision steps.

\subsection{Encoder-decoder Framework}
In an encoder-decoder framework, the model separates reusable instance encoding from step-wise decision decoding. 
The input instance $\mathcal{I}$ contains the static information of the problem, which does not change during the decision process, while the step-dependent decision context $c_t$ contains dynamic information that evolves across decision steps. 
The encoder first processes $\mathcal{I}$, and the resulting representation is reused by the decoder across multiple autoregressive decision steps. 
Formally, this framework can be written as
\begin{equation}
    \begin{aligned}
        \xi_t &= \bigl(\mathrm{Enc}_{\theta}(\mathcal{I}), c_t\bigr),
        \quad a_t \sim \mathrm{Dec}_{\theta}(\cdot \mid \xi_t),\\
        \hat{s} &= \mathcal{R}(\mathcal{I}, a_{1:T}).
    \end{aligned}
    \label{eq:encoder_decoder_framework}
\end{equation}
Here, $\xi_t$ denotes the conditioning information used at decision step $t$, and $\mathcal{R}$ denotes the rollout procedure that maps the generated action sequence to the final solution. 
The defining property of this framework is that the encoder-computed representation $\mathrm{Enc}_{\theta}(\mathcal{I})$ is reused across multiple decision steps.

Under this definition, SLIM~\citep{SLIM} belongs to the encoder-decoder framework for scheduling: its encoder computes JSSP instance embeddings through a single forward pass, and its decoder reuses these embeddings at each step together with a step-dependent context vector, such as machine completion times, for decision making. 
This design is also common in neural combinatorial optimization, as exemplified by the AM~\citep{kool2018attention}, where node embeddings computed by an attention encoder are reused by an autoregressive decoder to construct a solution.

\subsection{Decoder-only Framework}
In a decoder-only framework, the model does not maintain an encoder-computed representation that is reused across decision steps. 
Instead, at each step, the decoder directly conditions on the input instance $\mathcal{I}$ and the step-dependent decision context $c_t$:
\begin{equation}
    \xi_t = \bigl(\mathcal{I}, c_t\bigr), \quad
    a_t \sim \mathrm{Dec}_{\theta}(\cdot \mid \xi_t), \quad
    \hat{s} = \mathcal{R}(\mathcal{I}, a_{1:T}).
    \label{eq:decoder_only_framework}
\end{equation}
Here, $\mathcal{I}$ denotes the static problem information, while $c_t$ captures the dynamic information required at step $t$. 
Some decoder-only methods instead use a step-dependent remaining subproblem $\mathcal{I}_t$, which can be written as $\mathcal{I}_t=\psi_t(\mathcal{I}, c_t)$ and $\xi_t=(\mathcal{I}_t,c_t)$. 
The defining property remains the same: no encoder-computed representation is reused across decision steps.

The rollout procedure $\mathcal{R}$ depends on the underlying solution paradigm. 
For construction methods~\citep{L2D}, $\mathcal{R}$ maps the dispatching action sequence $a_{1:T}$ to a complete feasible solution by progressively extending a partial solution. 
For improvement methods~\citep{L2S,TBGAT}, $\mathcal{R}$ applies the selected local moves to an initial feasible solution and produces a trajectory of feasible solutions. 
Since the transition is solution-to-solution, the process can be stopped at any step and still returns a complete feasible solution.

\subsection{Encoder-only Framework}
Under the above taxonomy, representative methods such as L2D~\citep{L2D} and L2S~\citep{L2S} follow a decoder-only framework, whereas SLIM~\citep{SLIM} and BOPO~\citep{liao2025bopo} follow an encoder-decoder framework because their pre-encoded instance representations are reused across decision steps.
In contrast, the encoder-only formulation in Eq.~\eqref{eq:encoder_only_framework} operates on complete solution representations and does not define solution generation as an autoregressive action sequence.
Each forward pass predicts a complete latent representation, and a separate non-neural decoding strategy maps the representation to a feasible schedule.
DiffuSchEd further performs multiple refinement steps over these complete representations without invoking intermediate scheduling environment interactions, while only selected outputs are decoded and evaluated.

\subsection{Rationale for the Framework Taxonomy}
DiffuSchEd follows an encode-decode pipeline, with \emph{encoder-only} referring specifically to the neural component, whose successive refinement steps proceed independently of feedback from the scheduling environment.

To motivate our classification, we start by reviewing how ReLD~\citep{RELD} classifies autoregressive construction methods.
ReLD classifies autoregressive construction methods by how many layers' outputs are reused across decoding steps.
For a model with $L$ layers, $L'$ denotes the number of initial layers whose outputs are reused.
\begin{itemize}
    \item \textbf{Decoder-only} ($L'=0$), e.g., BQ-NCO~\citep{drakulic2023bq}.
    \item \textbf{Heavy decoder} ($0<L'<L-1$), e.g., LEHD~\citep{luo2023neural}.
    \item \textbf{Light decoder} ($L'=L-1$), e.g., AM~\citep{kool2018attention} and POMO~\citep{kwon2020pomo}.
\end{itemize}

In job shop scheduling, repeated interactions with the environment can incur substantial computational cost because state updates must account for job precedence, machine capacity, and operation timing (see Table~\ref{tab:runtime_breakdown} for the runtime breakdown of BOPO and TBGAT).
This motivates us to distinguish frameworks by whether successive neural predictions depend on updates to the scheduling state.
Our classification incorporates ReLD's classification.
We retain ReLD's decoder-only category and treat its heavy- and light-decoder categories as subtypes of encoder-decoder.
The classification also includes encoder-only methods, whose neural inference refines complete latent solution representations independently of scheduling state updates, with feasibility enforced during decoding. 


\section{Comparison of JSSP Solution Representations}   \label{app:solution_representation}
Unlike sequential construction methods, the model does not define a solution by progressively selecting dispatching decisions. 
Instead, it needs a representation that can be predicted as a whole and then converted into a feasible solution by a separate decoding procedure. 
Therefore, before designing the learning objective and decoding strategy, we first need to determine what form of solution is suitable for the global prediction target.
We consider two possible representations: sequence-based solutions and disjunctive-graph solutions.

\begin{figure}[H]
    \centering
    \includegraphics[width=0.99\columnwidth]{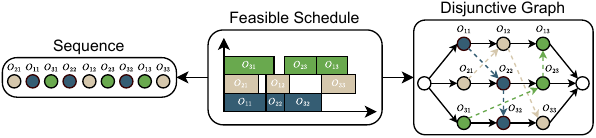}
    \caption{Two representations of a feasible JSSP schedule.}
    \label{fig:solution_encoding}
\end{figure}

\paragraph{Sequence-based solution.}
A straightforward choice is to encode a solution as a sequence of operations. 
Such a representation imposes a global order over all operations, while the feasibility with respect to job precedence constraints can be handled by a precedence-aware decoding or schedule-generation procedure. 
In this sense, the neural model only needs to predict a priority score for each operation, and a feasible operation sequence can be obtained by sorting or selecting operations according to these scores under the precedence constraints.
These priority scores can be produced by a lightweight node-based model that maintains only one embedding per operation.
A concern with using global operation sequences as training targets is their representational redundancy.


\paragraph{Representation redundancy.}
To quantify this ambiguity, we enumerate all job precedence feasible operation sequences for 1,000 randomly generated $3\times3$ JSSP instances. We use append schedule generation to compute their makespans and group sequences that induce the same immediate successor chains on every machine.

\begin{table}[H]
\centering
\small
\setlength{\tabcolsep}{5pt}
\caption{Redundancy of sequence representations on 1,000 randomly generated $3\times3$ JSSP instances. Entries are mean counts per instance, and Seq./Graph denotes the ratio between the average counts.}
\label{tab:representation_redundancy}
\begin{tabular}{@{}lrrr@{}}
\toprule
Solution set & Sequence & Graph & Seq./Graph \\
\midrule
Feasible & 1,680 & 89.563 & $18.76\times$ \\
Optimal  & 214.234 & 1.887 & $113.53\times$ \\
\bottomrule
\end{tabular}
\end{table}

As shown in Table~\ref{tab:representation_redundancy}, the 1,680 feasible sequence representations correspond to only 89.563 distinct graph solutions on average, indicating an approximately $18.76\times$ representational redundancy. The effect is even more pronounced among optimal solutions: 214.234 optimal sequences correspond to only 1.887 distinct optimal graph solutions on average. Thus, many sequence labels differ only in the interleaving of operations that does not alter the underlying machine orders or makespan. The disjunctive graph representation removes these irrelevant distinctions and represents each equivalence class of global sequences through the machine relations that determine the schedule, providing a more canonical target for whole-solution prediction.

\paragraph{Disjunctive-graph-based solution.}
This observation motivates representing a solution by its disjunctive graph. 
In a disjunctive graph, operations are represented as nodes. 
The conjunctive arcs encode the fixed precedence constraints between operations within the same job, while the disjunctive arcs connect operations that compete for the same machine. 
The conjunctive arcs are determined by the instance, whereas the machine order is encoded by selecting immediate successor relations among operations processed on the same machine.

This representation naturally separates fixed constraints from decision variables. 
Since the job precedence relations are already encoded by the conjunctive arcs, constructing a feasible solution only requires determining an immediate successor chain for each machine.
In an operation-relation matrix, each directed relation represents a candidate adjacency in a machine sequence:
selecting $i\rightarrow j$ means that operation $O_i$ is the immediate predecessor of operation $O_j$ on their shared machine, whereas $j\rightarrow i$ represents the reverse adjacency.
Here, \emph{immediate} refers to adjacency in the machine sequence rather than temporal contiguity.

Compared with the previous representation, the disjunctive graph encoding leads to a simpler and more direct learning target. 
Rather than predicting a global or machine-wise permutation, the model only performs binary classification on directed operation relations. 
For each ordered operation pair $(i,j)$, the model predicts the probability that $i\rightarrow j$ is selected as an immediate successor relation.
These probabilities form an operation-relation probability matrix, while the remaining feasibility constraints are handled by a non-neural decoding procedure.

Although our dense implementation incurs a quadratic storage cost by maintaining $O(N^2)$ directed edge embeddings for $N$ operations, we chose the disjunctive graph for the initial instantiation of our framework.
Its machine-wise successor relations give the same training target to global sequences that differ only in how independent operations are interleaved.
Disjunctive graphs are also an established representation of complete schedules in learning-based JSSP, as exemplified by improvement methods such as L2S and TBGAT~\citep{L2S,TBGAT}.
Related graph formulations are used to encode scheduling states during construction in JSSP and FJSP~\citep{L2D,HGNN}.

\section{More Details on Decoding and Training}
\label{app:decoding_training_details}

\subsection{BCE Instantiation of the Ideal Decoding}
For binary operation relation labels, we instantiate the discrepancy in Eq.~\eqref{eq:decoder_definition1} as edge-wise binary cross-entropy (BCE), which is widely used to train edge heatmaps in routing methods~\citep{joshi2019efficient,sun2023difusco,li2023t2t,li2024fast,wang2025efficient}.
The ideal decoding objective then becomes
\begin{equation}
\label{eq:decoder_definition_bce}
\begin{aligned}
s^*(\mathcal{I},H)
&=
\mathcal{D}(\mathcal{I},H) \\
&:=
\arg\min_{s\in\mathcal{S}(\mathcal{I})}
\ell_{\mathrm{BCE}}\bigl(L(s),H\bigr), \\[2pt]
\ell_{\mathrm{BCE}}\bigl(L(s),H\bigr)
&=
-\left\langle L(s),\log H\right\rangle \\
&\quad
-\left\langle
\mathbf{1}-L(s),\log(\mathbf{1}-H)
\right\rangle .
\end{aligned}
\end{equation}
The discrepancy is evaluated only over candidate directed relations between operations processed on the same machine.

\subsection{Decoding Strategy Details}
\label{app:dec_alg}
The role of decoding is to map the network output, namely the predicted heatmap $H$, to a feasible schedule from which the makespan can be computed. This process consists of two stages: resolving operation ordering and assigning operation start times. We use maxprob or greedy for the first stage, and insert or append for the second stage.

For maxprob, Algorithm~\ref{alg:hpee_decoding} implements the decoding strategy summarized in the main paper.
It first extracts a machine queue by greedily exploiting high-probability relations under degree and acyclicity constraints, and then repairs job precedence conflicts through a precedence-aware bubble procedure.
\begin{algorithm}[t]
\caption{\textsc{High-probability Edge Exploitation Decoding}}
\label{alg:hpee_decoding}
\begin{algorithmic}[1]
\STATE \textbf{Input:} Instance $\mathcal{I}$ and predicted heatmap $H$
\STATE \textbf{Output:} Feasible operation sequence $\pi$
\STATE Obtain $\{\mathcal{O}_m\}_{m=1}^{M}$ and
$\operatorname{Pred}_{\mathrm{job}}(i)$ from $\mathcal{I}$
\STATE \textbf{Stage 1: High-probability Edge Queue Extraction}
\STATE $\mathcal{Q}\leftarrow\emptyset$
\FOR{each machine $m=1,\ldots,M$}
    \STATE $\mathcal{E}_m \leftarrow \{(i,j)\mid i,j\in\mathcal{O}_m,\ i\neq j\}$
    \STATE Sort $\mathcal{E}_m$ in descending order according to $H_{ij}$
    \STATE $\mathcal{C}_m \leftarrow \emptyset$
    \STATE Greedily select edges from $\mathcal{E}_m$ into $\mathcal{C}_m$ under degree and acyclicity constraints
    \STATE Stop when $|\mathcal{C}_m|=|\mathcal{O}_m|-1$
    \STATE Recover the machine queue $Q_m$ from the selected chain $\mathcal{C}_m$
    \STATE $\mathcal{Q}\leftarrow\mathcal{Q}\cup\{Q_m\}$
\ENDFOR

\STATE \textbf{Stage 2: Precedence-aware Bubble Repair}
\STATE $\pi\leftarrow [\ ]$, $\mathcal{V}\leftarrow\emptyset$

\WHILE{$|\pi|<N$}
    \STATE $\mathrm{progress}\leftarrow\mathrm{False}$
    \FOR{each non-empty machine queue $Q_m\in\mathcal{Q}$}
        \STATE $i\leftarrow \mathrm{front}(Q_m)$
        \IF{all job predecessors of $i$ are in $\mathcal{V}$}
            \STATE Append $i$ to $\pi$ and pop $i$ from $Q_m$
            \STATE $\mathcal{V}\leftarrow\mathcal{V}\cup\{i\}$
            \STATE $\mathrm{progress}\leftarrow\mathrm{True}$
        \ENDIF
    \ENDFOR

    \IF{$\mathrm{progress}=\mathrm{False}$}
        \STATE $\mathcal{U}\leftarrow\{i\notin\mathcal{V}\mid \text{all job predecessors of }i\text{ are in }\mathcal{V}\}$
        \STATE $i^*\leftarrow \arg\max_{i\in\mathcal{U}}\Delta(i)$
        \STATE Move $i^*$ to the front of its machine queue
    \ENDIF
\ENDWHILE

\RETURN $\pi$
\end{algorithmic}
\end{algorithm}

\paragraph{Precedence repair score.}
Moving a job-ready operation $i$ to the front changes only a few local relations in its machine queue. Let $h$ be the current queue head, $p$ and $n$ be the predecessor and successor of $i$ in the queue, and $\ell$ be the latest operation from the same machine already appended to $\pi$. We define
\begin{equation}
\operatorname{logit}(H_{uv})=\log\frac{H_{uv}}{1-H_{uv}},
\end{equation}
and denote the affected relations before and after the move by
\begin{equation}
\begin{aligned}
\mathcal{E}_{i}^{-}&=\{(\ell,h),(p,i),(i,n)\},\\
\mathcal{E}_{i}^{+}&=\{(\ell,i),(i,h),(p,n)\},
\end{aligned}
\end{equation}
where relations involving a nonexistent $\ell$ or $n$ are omitted. The repair score is
\begin{equation}
\Delta(i)
=
\sum_{(u,v)\in\mathcal{E}_{i}^{+}}\operatorname{logit}(H_{uv})
-
\sum_{(u,v)\in\mathcal{E}_{i}^{-}}\operatorname{logit}(H_{uv}).
\end{equation}
Selecting the available operation with the largest $\Delta(i)$ preserves high probability machine relations as much as possible while resolving the current precedence conflict.

\paragraph{Greedy ordering.}
As a simple alternative to maxprob, greedy repeatedly selects the highest scoring currently available operation until all operations have been selected. If an operation has previously been selected on the candidate's machine, the score is the predicted relation from the latest selected operation to the candidate. For the first operation on a machine, the score is instead the complement of its largest incoming probability from another operation on that machine. Restricting the candidates to currently available operations preserves job precedence, while the resulting sequence determines the machine order.

\paragraph{Schedule generation.}
Given the resulting operation sequence, append schedules each operation after both its job predecessor and the current completion time of its machine. Insert instead places the operation in the earliest feasible interval on that machine, allowing available gaps to be utilized. Both schemes produce a feasible schedule whose makespan is used for evaluation~\citep{artigues2005schedule,giffler1960algorithms}.

\subsection{Positive-edge Weighted Training Objective}
Let $s^{\mathrm{tar}}\in\mathcal{S}(\mathcal{I})$ denote the target feasible schedule.
Because the fixed conjunctive arcs are determined by the instance, the loss is computed over the candidate directed disjunctive edge set
\begin{equation}
\mathcal{E}(\mathcal{I})
=
\left\{
(i,j)
\mid
i\neq j,\;
m(i)=m(j)
\right\},
\label{eq:candidate_edge_set}
\end{equation}
where $m(i)$ denotes the machine on which operation $O_i$ is processed.
The standard BCE loss is
\begin{equation}
\label{eq:edge_bce_loss}
\begin{aligned}
\mathcal{L}_{\mathrm{BCE}}
=
-\sum_{(i,j)\in\mathcal{E}(\mathcal{I})}
\Bigl[
&x_{0,ij}\log \hat{H}_{ij} \\
&+
\bigl(1-x_{0,ij}\bigr)
\log\bigl(1-\hat{H}_{ij}\bigr)
\Bigr],
\end{aligned}
\end{equation}
where $x_{0,ij}=L_{ij}(s^{\mathrm{tar}})=1$ indicates that $i\rightarrow j$ appears in the target solution.

Only direct successor relations in each machine sequence are positive.
For an $n\times m$ JSSP instance, each machine has $n(n-1)$ candidate directed edges but only $n-1$ positive edges.
The negative-to-positive ratio is therefore
\begin{equation}
\rho(\mathcal{I})
=
\frac{N_{\mathrm{neg}}}{N_{\mathrm{pos}}}
=
\frac{mn(n-1)-m(n-1)}{m(n-1)}
=n-1.
\label{eq:edge_imbalance_ratio}
\end{equation}
For example, positive relations constitute only $45/450=10\%$ of the candidate directed edges in a $10\times5$ instance.
This imbalance motivates the positive-edge weighting used in Eq.~\eqref{eq:pew_bce_loss}.

\section{Discrete Diffusion and Latent Refinement}
\label{app:diffusion_details}

\subsection{Categorical Forward Process}

Let $x_0=L(s^{\mathrm{tar}})$ be the binary operation relation label of the target schedule.
Following the uniform categorical transition used in discrete diffusion models~\citep{hoogeboom2021argmax,austin2021structured}, the forward transition at step $t$ is
\begin{equation}
Q_t
=
(1-\beta_t)\mathbf{I}_2
+\frac{\beta_t}{2}\mathbf{1}\mathbf{1}^{\top},
\end{equation}
where $\beta_t$ controls the noise level, and the cumulative transition matrix is $\bar{Q}_t=Q_1Q_2\cdots Q_t$.
Given the one-hot representation $\mathbf{x}_{0,ij}$ of each clean binary relation $x_{0,ij}$, the forward noising process is applied independently to each candidate relation:
\begin{equation}
q(x_t\mid x_0)
=
\prod_{i,j}
\operatorname{Cat}
\left(
x_{t,ij};
\mathbf{p}=\mathbf{x}_{0,ij}\bar{Q}_t
\right).
\label{eq:categorical_forward}
\end{equation}
Although the diffusion states are binary, the denoising network predicts a probabilistic relaxation $\hat{x}_0\in\mathcal{H}(\mathcal{I})$ of the clean relation label.

\subsection{\texorpdfstring{$x_0$}{x0}-prediction Training}

During training, we sample a diffusion step $t$ and draw $x_t$ from the categorical forward process in Eq.~\eqref{eq:categorical_forward}.
The model is trained to recover the clean relation label using the same positive-edge weighted objective defined in Eq.~\eqref{eq:pew_bce_loss}:
\begin{equation}
\mathcal{L}_{\mathrm{diff}}
=
\mathbb{E}_{x_0,t,x_t}
\left[
\ell_{\mathrm{PEW\text{-}BCE}}
\bigl(x_0,f_\theta(x_t,t,\mathcal{I})\bigr)
\right].
\label{eq:discrete_diffusion_loss}
\end{equation}
Thus, diffusion changes how the neural component receives and refines the latent representation, while leaving the prediction target and decoding strategy unchanged.

\subsection{Iterative Latent Refinement}

At inference, let $t_0>\cdots>t_K$ denote the selected denoising steps.
Starting from a random binary relation matrix $x_{t_0}$, Eq.~\eqref{eq:diffusion_inference} alternates clean-representation prediction, Bernoulli sampling, and categorical re-noising.
This process stacks neural computation entirely in the latent representation space: no feasible schedule is maintained and no scheduling environment is invoked during refinement.
Only heatmaps selected for evaluation are mapped to feasible schedules through the decoding strategy.

\section{Denoising Network Details}
\label{app:network_details}

\subsection{Input and Relation Encoding}
\label{app:input_relation_encoding}

Following ReSched~\citep{xiaoresched}, we keep the instance representation minimal and encode only information required by the JSSP definition.
For each operation $O_i$, the raw node feature is its processing time $d_i$, while each directed operation pair $(i,j)$ is assigned a scalar categorical feature $r_{ij}$ indicating its structural relation:
\begin{equation}
h_i^{0}=\phi_h(d_i),
\qquad
e_{ij}^{0}=\phi_e(r_{ij}).
\label{eq:network_input_embedding}
\end{equation}
Here, $r_{ij}$ distinguishes same-machine relations, successor and predecessor relations, and pairs without a direct structural relation.
Unlike formulations that only pass messages through adjacent operations, we directly connect each operation to all of its predecessors and successors within the same job.
This connection facilitates direct information flow along the job sequence without relying solely on propagation through intermediate nodes.

\subsection{Diffusion Conditioning}
\label{app:diffusion_conditioning}

The noisy latent $x_t$ is embedded as part of the initial directed edge representation.
The diffusion step $t$ is encoded using a sinusoidal embedding and added to the edge embeddings at each encoder layer.
Thus, the network conditions its prediction of $\hat{x}_0$ on both the current noisy latent and the denoising step without requiring an additional conditioning module.

\subsection{Edge-conditioned Node Attention}
\label{app:edge_conditioned_attention}

In a standard Transformer encoder, attention between two nodes is computed only from their node embeddings.
This does not explicitly account for the directed edge states required by operation relation prediction.
Given operation embeddings $h_i$ and $h_j$, we first compute a node-only attention score
\begin{equation}
a_{ij}=W_Qh_i+W_Kh_j.
\end{equation}
We then condition this score on the current directed edge embedding $e_{ij}$:
\begin{equation}
\label{eq:node2edge}
\begin{aligned}
\alpha_{ij}
&=
\operatorname{softmax}_{j}\left(a_{ij}+W_a z_{ij}\right), \\
z_{ij}
&=
\sigma\left(
W_g^h a_{ij}\odot W_g^e e_{ij}
+
W_b^h a_{ij}
+
W_b^e e_{ij}
\right).
\end{aligned}
\end{equation}
Here, $\odot$ denotes element-wise multiplication, $\sigma(\cdot)$ is the activation function, and all $W$ terms denote learnable projections.
The term $a_{ij}$ in the attention logits retains the node-only attention score as a residual component.
The node and edge embeddings are then updated as
\begin{equation}
h_i'
=
W_O\sum_j\alpha_{ij}W_Vh_j,
\qquad
e_{ij}'=W_Ez_{ij}.
\label{eq:network_embedding_updates}
\end{equation}

\subsection{Edge Transpose and Heatmap Projection}

To model the dependency between opposite directed relations, we introduce edge transpose into the initial edge representation.
Following asymmetric relation modeling in routing~\citep{yi2026radar}, this allows the representation of $i\rightarrow j$ to access information from its reverse counterpart $j\rightarrow i$.
Each directed edge is therefore initialized using both its forward and reverse relation features.
This design matches disjunctive arcs, whose two directions represent competing ordering decisions.
Finally, the edge embeddings from the last encoder layer are projected to the operation relation heatmap $\hat{x}_0$ through a shared $1\times1$ convolution.

\section{Motivation for \texorpdfstring{$x_0$}{x0} Prediction}
\label{app:x0_prediction}
DiffuSchEd adopts the discrete categorical diffusion process described in Appendix~\ref{app:diffusion_details}. To clarify our choice of prediction parameterization, we recall the Gaussian case, in which the relation between clean target prediction and noise prediction has a simple closed form. This Gaussian formulation is used only for illustration and is not part of our model.

For a continuous clean representation $z_0$, the standard Gaussian forward process produces
\begin{equation}
z_t
=
\sqrt{\bar{\alpha}_t}z_0
+
\sqrt{1-\bar{\alpha}_t}\epsilon,
\qquad
\epsilon\sim\mathcal{N}(0,I),
\label{eq:gaussian_forward_illustration}
\end{equation}
where $\bar{\alpha}_t$ controls the noise level. Once $z_t$ and $t$ are given, clean target prediction and noise prediction are mutually convertible:
\begin{equation}
\begin{aligned}
\hat{\epsilon}
&=
\frac{z_t-\sqrt{\bar{\alpha}_t}\hat{z}_0}
{\sqrt{1-\bar{\alpha}_t}},\\
\hat{z}_0
&=
\frac{z_t-\sqrt{1-\bar{\alpha}_t}\hat{\epsilon}}
{\sqrt{\bar{\alpha}_t}}.
\end{aligned}
\label{eq:gaussian_parameterization_conversion}
\end{equation}
Thus, under the Gaussian forward process, the two targets provide alternative parameterizations of the reverse process. Although they are algebraically convertible, their optimization behavior may differ because of loss scaling and target alignment. Direct clean target prediction is also consistent with consistency-style generative modeling~\citep{song2023consistency} and recent diffusion-based COP solvers~\citep{li2024fast,wang2025efficient}.

DiffuSchEd instead operates on discrete binary operation relation labels. The corrupted state $x_t$ is sampled using the categorical transition in Eq.~\eqref{eq:categorical_forward}, and the network predicts the probability of the clean relation label $x_0$ under the objective in Eq.~\eqref{eq:discrete_diffusion_loss}. During inference, the predicted clean representation is sampled and categorically re-noised as described in Eq.~\eqref{eq:diffusion_inference}. Thus, DiffuSchEd adopts $x_0$ prediction within a discrete diffusion process and does not introduce or predict additive Gaussian noise.

\section{Additional Experimental Details}
\label{app:experimental_details}

\subsection{Training Data and Evaluation Benchmarks}

For training, we generate synthetic JSSP instances following the Taillard~\citep{taillard1993benchmarks} generation protocol, which is widely adopted in learning-based JSSP methods.
Following TBGAT~\citep{TBGAT}, we include training instances up to $30\times15$.
We perform mixed-size training over eight problem sizes:
$10\times10$, $15\times10$, $15\times15$, $20\times10$, $20\times15$, $20\times20$, $30\times10$, and $30\times15$, and jointly train a single model on instances from all eight sizes.
For each size, we sample 20,000 instances and use the CP-SAT solver in OR-Tools to solve each instance with a time limit of 1,800 seconds.
The solutions obtained within the time limit are used as training labels.

For evaluation, we test DiffuSchEd on standard open JSSP benchmarks, including Taillard~\citep{taillard1993benchmarks}, DMU~\citep{demirkol1998benchmarks}, ABZ~\citep{adams1988shifting}, ORB~\citep{applegate1991computational}, YN~\citep{yamada1992genetic}, LA~\citep{lawrence1984resouce}, FT~\citep{muth1963probabilistic}, and SWV~\citep{storer1992new}.
These benchmarks cover diverse instance scales and distributions, allowing us to assess generalization beyond the synthetic training distribution.
Following common practice, we report the optimality gap with respect to the optimal solution or the best-known solution of each benchmark instance.

\subsection{Details on Training Labels}
CP-SAT is a constraint programming solver in Google's OR-Tools optimization suite.
It has demonstrated strong performance on scheduling benchmarks and is commonly used as an exact solver baseline in neural combinatorial optimization studies of job-shop scheduling~\citep{L2S,TBGAT,SLIM}.
We therefore use CP-SAT to generate our first set of training labels, with one CPU core and a time limit of 1,800\,s per instance.
This budget controls labeling cost while yielding provably optimal training labels at each of the eight training sizes.
Even at $20\times20$, where the optimality certification rate is lowest, CP-SAT certifies 1.3\% of the instances as optimal (Table~\ref{tab:training_label_statistics}).

\begin{table}[ht]
\centering
\caption{Training label statistics by problem size.}
\label{tab:training_label_statistics}
\scriptsize
\setlength{\tabcolsep}{1.1pt}
\begin{tabular}{c|*{7}{c|}c@{}}
\toprule
\multicolumn{1}{c|}{\textbf{Metric} (\%)} & \multicolumn{1}{c}{10\texttimes{}10} & \multicolumn{1}{c}{15\texttimes{}10} & \multicolumn{1}{c}{15\texttimes{}15} & \multicolumn{1}{c}{20\texttimes{}10} & \multicolumn{1}{c}{20\texttimes{}15} & \multicolumn{1}{c}{20\texttimes{}20} & \multicolumn{1}{c}{30\texttimes{}10} & \multicolumn{1}{c@{}}{30\texttimes{}15} \\
\midrule
CP-SAT Optimal & 100.0 & 98.5 & 84.0 & 90.7 & 14.1 & 1.3 & 99.5 & 33.1 \\
\midrule
\midrule
Tabu Overlap       &  75.2 & 47.8 & 64.1 & 16.7 & 27.7 & 31.1 &  6.4 &  9.9 \\
\bottomrule
\end{tabular}
\end{table}

To reduce labeling cost and assess DiffuSchEd's robustness across label sources, we relabel the same instances using the hash-based tabu search component of HTSFP~\citep{HTSFP}.
HTSFP is a population-based heuristic for job-shop scheduling that combines tabu search, a local-search metaheuristic for combinatorial optimization, with frequent pattern mining.
Each tabu search run uses one CPU core and has a time limit of 300\,s, with early stopping if it reaches a makespan that CP-SAT has certified as optimal for that instance.
For each training instance, we extract directed machine adjacency edges from both labels, where $u \to v$ means that operation $v$ immediately follows operation $u$ on the same machine.
We define overlap as the number of directed edges shared by the two labels divided by $M(J-1)$, the total number of such edges in either label for an instance with $J$ jobs and $M$ machines.
Table~\ref{tab:training_label_statistics} reports the mean overlap across instances of each training size.
The overlap averages about 35\% across the eight sizes, indicating that the two label sources often provide different local operation orderings as supervision.

\subsection{Baselines}

We compare DiffuSchEd with classical priority dispatching rules (SPT, MWR, and MOR), neural construction methods (L2D~\citep{L2D}, SLIM~\citep{SLIM}, and BOPO~\citep{liao2025bopo}), and neural improvement methods (L2S~\citep{L2S} and TBGAT~\citep{TBGAT}). Together, they cover representative heuristic and neural solvers under both construction and improvement paradigms.

\subsection{Training and Inference Configuration}

DiffuSchEd uses a 12-layer Transformer-based denoising network.
The node embedding dimension is set to 64, while the edge embedding dimension is set to 32.
Since the node-to-edge transformation in Eq.~\eqref{eq:node2edge} directly affects the expressiveness of edge representations, we use 32 attention heads, matching the edge embedding dimension, to preserve sufficient edge-level capacity.
We train the model for 40 epochs using a learning rate of $5\times10^{-4}$.
For validation, we reserve 10 instances for each of the eight training sizes and evaluate the model every 0.5 epoch.
We save the checkpoint with the lowest average validation gap across all eight sizes, while training typically converges around epoch 30.

During inference, we report two settings with different time budgets.
DiffuSchEd$_{30\text{--}200}$ uses a single trajectory with batch size one and adopts size-dependent denoising steps: 30 steps for instances with fewer than 50 jobs, 100 steps for 50-job instances, and 200 steps for 100-job instances.
DiffuSchEd$_{1000}$ uses parallel trajectories under approximately 1,000 denoising network evaluations per instance, with 32, 10, and 5 parallel trajectories for 30, 100, and 200 denoising steps, respectively.

\subsection{Decoding Variants and Comparison Protocol}
\label{app:decoding_comparison}

\paragraph{Decoding variants.}
We combine \emph{maxprob} and \emph{greedy} for operation ordering with \emph{insert} and \emph{append} for schedule generation. Maxprob constructs machine queues from relations with high predicted probabilities and repairs precedence conflicts as detailed in Sec.~\ref{app:dec_alg} and Algorithm~\ref{alg:hpee_decoding}, whereas greedy repeatedly selects the highest scoring available operation. Insert uses the earliest feasible idle interval, while append places each operation after its job predecessor and the latest scheduled operation on the same machine~\citep{artigues2005schedule,giffler1960algorithms}. Their four crossed combinations are evaluated, with \emph{maxprob+insert} serving as the complete decoding strategy.

\paragraph{Evaluation protocol.}
On Taillard $15\times15$ instances, all four variants decode identical heatmaps from 32 parallel trajectories at each of 30 diffusion steps under the DiffuSchEd$_{1000}$ setting. At each step, gaps are first averaged over trajectories for each instance. The solid curves in Fig.~\ref{fig:decoder_comparison} report the mean across instances, and the shaded regions indicate one standard deviation across instances.

\subsection{Runtime Measurement and Comparison under Matched Time Budgets}
\label{app:matched_time_budgets}

\paragraph{Runtime measurement.}
We use the inference settings in Table~\ref{tab:jssp_open}.
For the benchmarks in Table~\ref{tab:runtime_breakdown}, the single-trajectory setting uses 30 denoising steps on FT $6\times6$ and Taillard $20\times20$, and 100 on DMU $50\times20$.
We therefore denote it as DiffuSchEd$_{30\text{--}100}$ in the runtime comparison.
Based on the improvement observed at later diffusion steps in Fig.~\ref{fig:decoder_comparison}, we decode heatmaps from the final 30\% of steps and retain the schedule with the smallest makespan.
We measure runtimes on an AMD EPYC 7702P 64-Core Processor and an NVIDIA GeForce RTX 3090 GPU.

\paragraph{Runtime accounting.}
In Table~\ref{tab:runtime_breakdown}, the \emph{Env.} category includes non-neural procedures that access the instance structure, scheduling constraints, or solution state, such as decoding, schedule construction, and solution evaluation.
``+'' separates encoder and decoder times for BOPO and separates decoding from subsequent environment execution for DiffuSchEd.
Within each construction trajectory, BOPO reuses one encoder output and makes $N-1$ decoder calls for an instance with $N$ operations (Table~\ref{tab:model_complexity}).
Additional computation allows BOPO to sample more construction trajectories and TBGAT to run more improvement steps.
For DiffuSchEd, the number of heatmaps selected for decoding provides an additional way to control runtime.

\paragraph{Comparison with neural baselines.}
To assess whether DiffuSchEd retains its solution-quality advantage under matched wall-clock budgets, we use the runtimes of its two inference settings in Table~\ref{tab:runtime_breakdown} as reference budgets.
We run successive batches of 512 samples for BOPO, extend the search for TBGAT, and report gaps at selected time points in Table~\ref{tab:time_nco}.
DiffuSchEd achieves the lowest gap at both matched budgets on Taillard $20\times20$ and DMU $50\times20$.
On FT $6\times6$, BOPO has the lowest gap at 0.3\,s, and DiffuSchEd reaches a zero gap at 0.5\,s.

\begin{table}[!t]
\centering
\caption{Mean optimality gaps under matched time budgets.
Bold marks the best gap where all three methods have results.}
\label{tab:time_nco}
\footnotesize
\setlength{\tabcolsep}{3pt}
\begin{tabular}{@{}c@{}}
\toprule
\begin{tabular*}{\columnwidth}{@{}c@{\hspace{4pt}}c|@{\extracolsep{\fill}\hspace{4pt}}*{5}{c}}
\makebox[7.7em][c]{\textbf{FT} $6\times6$} & \textbf{Time (s)} & \textbf{0.1} & \textbf{0.2} & \textbf{0.3} & \textbf{0.4} & \textbf{0.5} \\
\midrule
BOPO       & Gap(\%)$\downarrow$ &  3.6 &  1.8 & \textbf{1.8} &  1.8 &  1.8 \\
TBGAT      & Gap(\%)$\downarrow$ & 10.9 & 10.9 &        10.9  &  7.3 &  7.3 \\
DiffuSchEd & Gap(\%)$\downarrow$ &      - &      - &         3.7  &      - & \textbf{0.0} \\
\end{tabular*} \\
\midrule\midrule
\begin{tabular*}{\columnwidth}{@{}c@{\hspace{4pt}}c|@{\extracolsep{\fill}\hspace{4pt}}*{5}{c}}
\makebox[7.7em][c]{\textbf{Taillard} $20\times20$} & \textbf{Time (s)} & \textbf{1.2} & \textbf{5} & \textbf{10} & \textbf{20} & \textbf{33.4} \\
\midrule
BOPO       & Gap(\%)$\downarrow$ &          8.8  &  8.1 &  7.7 &  7.4 &  7.0 \\
TBGAT      & Gap(\%)$\downarrow$ &         21.0  & 18.3 & 17.2 & 15.6 & 14.3 \\
DiffuSchEd & Gap(\%)$\downarrow$ & \textbf{6.9} &      - &      - &      - & \textbf{3.8} \\
\end{tabular*} \\
\midrule\midrule
\begin{tabular*}{\columnwidth}{@{}c@{\hspace{4pt}}c|@{\extracolsep{\fill}\hspace{4pt}}*{6}{c}}
\makebox[7.7em][c]{\textbf{DMU} $50\times20$} & \textbf{Time (s)} & \textbf{3} & \textbf{10} & \textbf{23.1} & \textbf{60} & \textbf{120} & \textbf{216} \\
\midrule
BOPO       & Gap(\%)$\downarrow$ & 16.0 & 14.9 &         14.3  & 14.1 & 14.0 & 13.6 \\
TBGAT      & Gap(\%)$\downarrow$ & 38.9 & 36.8 &         35.0  & 32.5 & 30.6 & 28.1 \\
DiffuSchEd & Gap(\%)$\downarrow$ &      - &      - & \textbf{9.2} &      - &      - & \textbf{7.8} \\
\end{tabular*} \\
\bottomrule
\end{tabular}
\end{table}

\begin{table}[!t]
\centering
\caption{Comparison with CP-SAT across 34 benchmark.}
\label{tab:time_cp}
\footnotesize
\setlength{\tabcolsep}{3pt}
\begin{tabular*}{\columnwidth}{@{\extracolsep{\fill}}c|cc|c}
\toprule
\multirow{2}{*}{\textbf{Budget}}
& \multicolumn{2}{c|}{\textbf{Mean gap (\%)}$\downarrow$}
& \multirow{2}{*}{\textbf{CP-SAT/Ours/Ties}} \\
& \textbf{CP-SAT} & \textbf{DiffuSchEd} & \\
\midrule
Small & 11.62 & \textbf{6.53} & 13/\textbf{21}/0 \\
Large &  8.57 & \textbf{4.36} & 12/\textbf{18}/4 \\
\bottomrule
\end{tabular*}
\end{table}

\paragraph{Comparison with CP-SAT.}
We compare CP-SAT with DiffuSchEd trained on CP-SAT labels.
The small budget pairs a 30\,s per-instance CP-SAT time limit with DiffuSchEd$_{30\text{--}200}$, and the large budget pairs a 210\,s limit with DiffuSchEd$_{1000}$.
We choose these limits using the corresponding DiffuSchEd runtimes on DMU $50\times20$ as a reference (Table~\ref{tab:runtime_breakdown}).
As shown in Table~\ref{tab:time_cp}, DiffuSchEd achieves lower mean gaps than CP-SAT under both the small budget (6.53\% vs.\ 11.62\%) and the large budget (4.36\% vs.\ 8.57\%), with lower gaps in 21 and 18 of the 34 benchmark settings, respectively.
Even when trained on schedules generated by CP-SAT, DiffuSchEd achieves lower mean optimality gaps than CP-SAT when solving the test instances under both evaluated budget settings.

\subsection{Ablation Configuration}
\label{app:ablation_configuration}

\paragraph{Evaluation protocol.}
We conduct ablation experiments on six benchmark settings spanning different problem distributions and sizes. Each instance is evaluated with 32 parallel trajectories. Diffusion-based variants use 30 diffusion steps per trajectory, and all variants receive the same budget of 30 network evaluations per trajectory. Within each trajectory, we retain the best decoded solution over the 30 predictions and then average the resulting gaps over the 32 trajectories and across instances. This mean-based evaluation reduces sensitivity to individual diffusion samples. We evaluate every variant with both the complete decoding strategy, \emph{maxprob+insert}, and the simplest decoding strategy, \emph{greedy+append}, to distinguish the contributions of the neural component from compensation provided by decoding heuristics.

\paragraph{Ablation variants.}
For \emph{Loss Function}, we replace PEW-BCE in Eq.~\eqref{eq:pew_bce_loss} with the standard BCE in Eq.~\eqref{eq:edge_bce_loss}. For \emph{Edge Transpose}, each directed edge is initialized without direct access to the feature of its reverse counterpart, while the remaining network design is unchanged. \emph{w/o Diffusion Refinement} removes the iterative diffusion process while retaining stochastic inputs and the same neural computation budget. At the network level, we remove the diffusion timestep input $t$ described in Sec.~\ref{sec:net_arc}, but retain a randomly sampled binary edge input. During training, rather than learning to recover the target heatmap from inputs at different noise levels, the network directly fits the target heatmap from the instance information and the random edge input. During inference, independent random edge inputs produce different heatmaps across forward passes; a prediction is not fed into the next pass, and the iterative transition in Eq.~\eqref{eq:diffusion_inference} is not performed. We execute 30 such independent predictions per trajectory, matching the number of network evaluations used by the diffusion model. All other components remain identical to DiffuSchEd, including PEW-BCE, edge transpose, the network architecture, and the decoding strategies.

\section{Related Work}

\paragraph{Classical methods for JSSP.}
Exact methods for JSSP include mixed-integer programming~\citep{manne1960job}, branch-and-bound~\citep{carlier1989algorithm}, and constraint programming~\citep{laborie2018ibm}. Although these methods can provide high-quality solutions, their search cost grows rapidly with problem size, and the solution quality obtained within a limited time budget can degrade significantly on large-scale instances. 
Another line of classical approaches relies on heuristic~\citep{sels2012comparison} and meta-heuristic~\citep{goncalves2005hybrid} methods. 
These methods typically use hand-crafted priority rules or search operators as the primary mechanism for constructing or improving solutions, making their performance sensitive to problem-specific design choices and parameter tuning.

\paragraph{Neural methods for JSSP.} 
One major line of neural methods for JSSP follows a \textbf{construction paradigm}, where a neural solver sequentially dispatches operations to build a complete solution.
A representative work is L2D~\citep{L2D}, which formulates JSSP solving as learning a priority dispatching rule and uses a graph neural network to encode the current scheduling state before selecting the next operation. 
Building on this paradigm, later works improve construction-based solvers through better neural networks and
training algorithms~\citep{park2021learning,park2021schedulenet}. 
More recently, SLIM~\citep{SLIM} trains a generative encoder-decoder model with a self-labeling strategy, where multiple sampled trajectory are evaluated and the best one is used as a pseudo-label. 
Despite these advances, construction-based neural methods still represent the solving process as a sequence of dispatching actions. 
Such a sequential formulation makes each rollout irreversible, and may cause redundant exploration in the action space, as different  sequences can map to the same solution.
Another line follows the \textbf{improvement paradigm}, where a neural solver starts from an existing feasible solution and iteratively modifies it to obtain a better solution. 
L2S~\citep{L2S} is a notable recent improvement-based method that trains an operator-selection policy via reinforcement learning; during inference, the learned policy selects from a set of expert-designed local search operators to modify the current solution.
However, such improvement-based methods are closely tied to the predefined operator set, which constrains the learned policy to a fixed set of hand-designed moves.
Moreover, restricting the search to feasible solutions may limit exploration flexibility~\citep{ma2023learning}.
Their iterative process also remains coupled with solution updates and evaluation, as each decision takes the current solution as input and requires evaluating the updated solution.
Despite these differences, representative methods from both paradigms are typically implemented with decoder-only or encoder-decoder frameworks and thus interleave step-wise neural decisions with procedures involving the scheduling environment.

\paragraph{Heatmap and diffusion methods for COP.}
Heatmap-based neural solvers have been explored in COPs by predicting the likelihood of solution components and then converting the prediction into feasible solutions through decoding strategy. 
For example, \citet{joshi2019efficient} propose a heatmap-based neural solver for TSP, where a graph neural network predicts edge probabilities and beam search is used to construct valid tours.
More recently, diffusion models have been introduced to COPs by generating solution representations through iterative denoising, with strong results on routing and graph problems such as TSP and MIS~\citep{sun2023difusco,li2023t2t,li2024fast,wang2025efficient}. 
Compared with routing and graph problems, JSSP involves precedence constraints, machine conflicts, and strong temporal dependencies, making heatmap generation and refinement more challenging.

\end{document}